\documentclass{article} % For LaTeX2e
\usepackage{iclr2026_conference,times}
\usepackage{booktabs, multirow}
\usepackage{amsmath,amsfonts,bm}

\def\eqref#1{equation~\ref{#1}}
\def\1{\bm{1}}

\DeclareMathAlphabet{\mathsfit}{\encodingdefault}{\sfdefault}{m}{sl}
\SetMathAlphabet{\mathsfit}{bold}{\encodingdefault}{\sfdefault}{bx}{n}

\usepackage{hyperref}
\usepackage{url}
\usepackage{graphicx}
\usepackage{caption} 
\usepackage{makecell}
\usepackage[dvipsnames]{xcolor}

\title{VoxelMem: video generation with 4D voxel control and memory}

\author{
\parbox{0.95\textwidth}{\centering
Zhiyuan Zhang$^{1}$\thanks{Work done during an internship at Robotics X, Tencent.},
Jingbo Zhang$^{2}$,
Zhitong Huang$^{1,3}$,
Qi Sun$^{1}$,
Haitao Lin$^{2}$,
Shenghao Zhang$^{2}$,
Yuzhen Liu$^{2}$,
Jing Liao$^{1}$\thanks{Corresponding author.}
\\[0.6em]
{\mdseries $^{1}$City University of Hong Kong \quad
$^{2}$Robotics X, Tencent \quad
$^{3}$ARC Lab, Tencent}
\\[0.4em]
{\mdseries \href{https://bestzzhang.github.io/VAM/}{\texttt{https://bestzzhang.github.io/VAM/}}}
}
}

\iclrfinalcopy 
\begin{document}

\maketitle
% Keep ICLR layout; strip conference header text for arXiv preprint.
\lhead{}
\rhead{}
\renewcommand{\headrulewidth}{0pt}

\definecolor{secondbest}{RGB}{230,120,20}
\begin{center}
        \centering
        \captionsetup{type=figure}
        \includegraphics[width=0.96\textwidth]{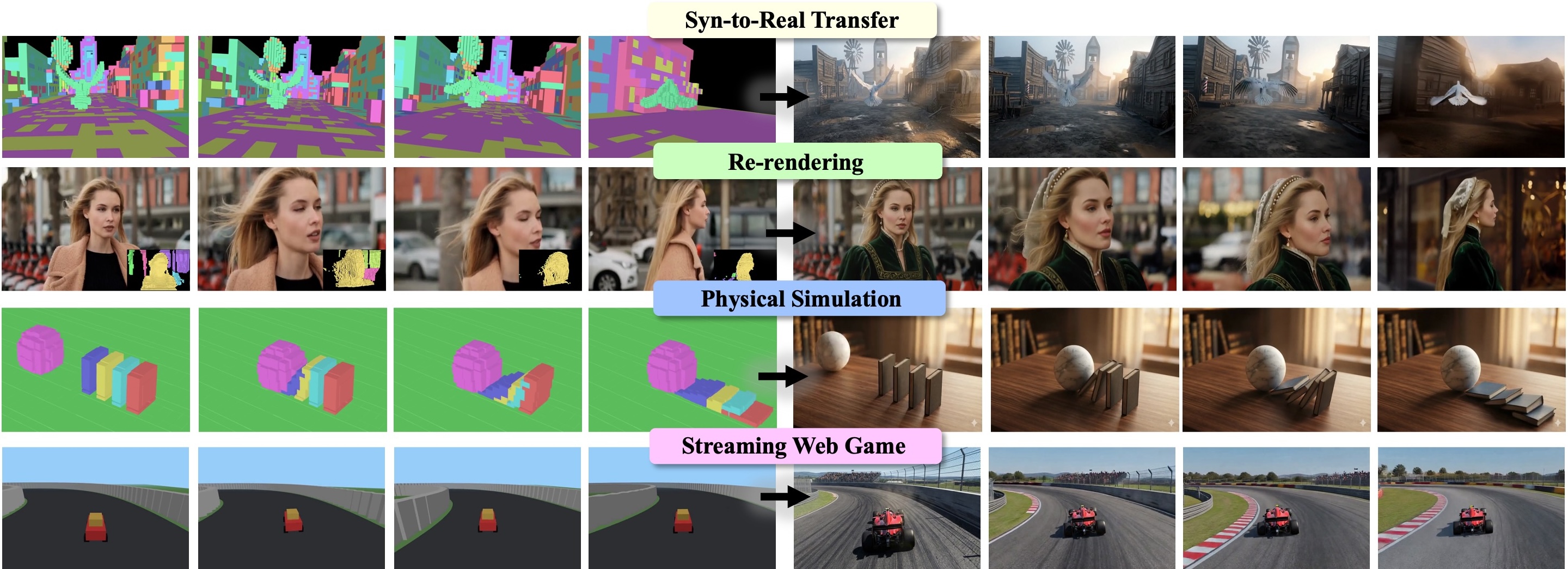}
         \captionof{figure}{Given 4D voxel controls, VoxelMem generates videos across diverse applications, including filmmaking (e.g., synthesis-to-real transfer and re-rendering), realistic physical simulation, and streaming web-game generation, while persistent voxel memory maintains long-term consistency.
}

        \label{fig:teaser}
    \end{center}%
    
\begin{abstract}
Long video generation remains limited by weak controllability, spatial drift, and memory loss when objects leave and re-enter the view. We propose \emph{VoxelMem}, a framework that uses 4D voxels as both controllable primitives and memory carriers. Each voxel stores time-dependent geometry, visibility, segmentation identity, and local appearance, enabling multi-granularity control from object-level layout to part-level motion. To maintain long-term consistency, VoxelMem combines local appearance propagated with voxel motion and global history frames retrieved by future voxel coverage, providing both fine-grained spatial correspondence and holistic scene references. We further extend VoxelMem to streaming generation by distilling the bidirectional model into a causal generator. Finally, we construct 4D video--voxel training data from synthetic rendered scenes and real-world videos to support multi-granularity control and memory learning.

\end{abstract}

\section{Introduction}

Recent advances in video generation models~\citep{yang2024cogvideox,wan2025wan,xing2025dynamicrafter} have produced impressive short clips, but long, controllable video generation remains an open problem. Existing methods face two key limitations. First, they rely mainly on global prompts or initial images, limiting fine-grained motion control~\citep{yang2025longlive,xiao2025videoauteur,meng2025holocine}. Second, they lack persistent 4D scene memory, causing spatial drift, identity loss, and inconsistent recovery of revisited regions~\citep{yu2025context,zhu2025aether,sun2025worldplay,xiao2026worldmem}. These limitations call for an explicit spatiotemporal representation that can support both controllable guidance and long-term scene memory. In this work, we introduce 4D voxels as such a representation. Voxels provide a simple and stable interface that is easy to craft, manipulate, and couple with physical simulation, while offering spatially grounded and memory-efficient slots for storing visual information. As illustrated in Fig.~\ref{fig:teaser}, this voxel-based representation enables voxel-controlled filming (rows~1--2), simulation-guided generation with physically plausible dynamics (row~3), and streaming web games (row~4).

Early controllable video generators operate in image space, using depth~\citep{lin2024ctrl,jiang2025vace}, sketches~\citep{xing2024tooncrafter,guo2024sparsectrl}, bounding boxes~\citep{wang2024boximator,ma2024trailblazer}, or segmentation maps~\citep{li2025magicmotion,xing2025motioncanvas} as frame-level guidance, but such image-space controls are limited in specifying 3D motion. Recent methods therefore introduce geometry-aware controls, such as dense point clouds~\citep{yu2024viewcrafter,huang2025voyager,ren2025gen3c}, sparse trajectories~\citep{gu2025diffusion,zhang2025flextraj}, 3D bounding boxes~\citep{wang2025cinemaster}, or hybrid foreground-background primitives~\citep{zheng2026versecrafter}. However, each representation has limitations. Dense point clouds provide geometric cues but are noisy, redundant, and difficult to author for dynamic objects. Sparse trajectories offer motion anchors but preserve little appearance or scene information. 3D bounding boxes encode object-level volume but are too coarse for fine-grained motion or deformation. Hybrid primitives~\citep{zheng2026versecrafter} partially bridge this gap by combining dense background points with foreground 3D Gaussian spheres, but still rely on predefined primitive shapes that are inflexible across object categories or granularities. These limitations motivate a volumetric, multi-granular control primitive, which our 4D voxels provide.

Beyond control, long video generation requires long-term scene memory, especially when dynamic objects leave and re-enter the field of view or when the camera revisits previously observed regions. Existing memory methods can be broadly grouped into non-geometric and geometry-based approaches. Non-geometric methods compress past context into learned tokens or implicit memory states~\citep{dalal2025one,zhang2025pretraining,cai2025mixture}, but such memories are not spatially grounded and cannot guarantee 3D consistency. Geometry-based methods take either a global or local form: global memory provides scene-level references to recover appearance and correct artifacts, while local memory establishes fine-grained spatial correspondences. Global memory methods select reference frames according to camera poses, 4D occupancy, or related geometric cues~\citep{yu2025context,huang2025memory,li2025vmem}, but keep appearance at the frame level and cannot assign visual information to precise spatial locations. Local memory methods usually update RGB point clouds to guide generation~\citep{huang2025voyager,wu2026video}, but attaching features to isolated points often produces fragmented references and loses surrounding image context. Recent methods further explore carrying latent-level features~\citep{yu2026mosaicmem,wang2026latent}, yet still suffer from two limitations: the carried patches are tied to the latent grid resolution and are therefore inflexible, while latent patches may contain entangled high-level semantics rather than clean local appearance. In contrast, 4D voxels provide stable spatiotemporal slots with explicit extent: each voxel can store features from a local image patch whose size adapts to the voxel scale, while the voxel field can index history frames by geometric coverage. This allows voxel memory to combine local correspondence with global reference retrieval, reducing fragmented point-based guidance while preserving coherent visual evidence for revisited regions and moving objects.

We realize these ideas in VoxelMem, a long video generation framework that uses 4D voxels as a unified representation for control and memory. It maintains a dynamically updated voxel field, where each voxel records its time-dependent position, segmentation identity, local image patch feature, and visibility. For future generation, the propagated voxel field provides two types of conditioning. The control path projects voxels into a color-coded canvas based on segmentation identity and injects its encoded latent through lightweight channel concatenation to guide layout and motion. The memory path combines local patch features splatted by propagated voxel geometry with globally retrieved history frames and injects them through sequence-level token concatenation. This design enables the video generator to use explicit voxel control, geometrically aligned local appearance, and holistic frame-level references within a single 4D representation.

We further extend VoxelMem to streaming generation for interactive applications. While bidirectional video diffusion models provide strong generation quality, their full-sequence denoising process is slow, making them unsuitable for real-time interactive applications such as web games. To address this, we distill the bidirectional model into a causal generator following the self-forcing training strategy of LongLive~\citep{yang2025longlive}, enabling autoregressive blockwise generation with cached historical states. We further adopt relative RoPE~\citep{yi2025deep} to improve temporal generalization over long videos. To adapt sequence-concatenated local voxel memory to causal inference, we propose an interleave-forcing scheme, where denoising tokens in each block attend only to the corresponding local memory tokens and past clean video tokens.

Training such a model requires paired video--voxel data at multiple granularities. We construct training pairs from both synthetic rendered scenes and real-world videos: synthetic data provides accurate 4D voxel fields but lacks real-world appearance diversity, while real-world data provides realistic appearance but requires estimating the underlying 4D structure. For synthetic data, we collect static and dynamic scenes and use Blender as the renderer: static meshes are voxelized using an AABB-based grid, while dynamic objects are converted into temporally consistent voxel trajectories through spatial hashing. For real videos, we first estimate a 4D scene field with long-range tracking~\citep{xiao2024spatialtracker} and obtain segmentation maps~\citep{ravi2024sam} to separate different objects and regions. We then cluster tracked points with similar motion patterns within each segment, producing voxel-like primitives at different granularities. The real-world videos are paired with estimated voxels, exposing the model to reconstruction and tracking noise. Both sources are normalized into the same 4D voxel format, allowing the model to learn realistic appearance and motion from real footage and accurate controllable geometry from synthetic data.

Our main contributions are:
\begin{itemize}
\item We introduce \textit{VoxelMem}, a video generation framework that uses multi-scale 4D voxels for both explicit control and long-term scene memory.
\item We propose a hybrid voxel memory that combines propagated local appearance features with globally retrieved history frames for consistent long video generation.
\item We extend voxel memory to streaming generation and propose interleave-forcing to make local memory injection compatible with causal inference.
\item We develop a 4D video--voxel data construction method using synthetic rendered scenes and real-world videos.
\end{itemize}

\section{Related Work}

\subsection{Controllable Video Generation}

Controllable video generation uses diverse conditions. Text, image, and camera guidance provide semantic, appearance, and viewpoint control~\citep{chen2024videocrafter2,guo2023animatediff,blattmann2023stable,yang2024cogvideox,wan2025wan,yang2024direct,yu2024viewcrafter}, but offer limited control over detailed object motion. Image-space controls such as boxes, masks, and depth improve spatial controllability~\citep{li2025magicmotion,xing2025motioncanvas,bhat2024loosecontrol,liu2026worldweaver,lin2024ctrl,jiang2025vace}, yet remain frame-wise and provide limited long-range correspondence.

Recent works therefore explore geometry-aware controls. Dense point clouds provide explicit correspondences but are noisy and redundant~\citep{bian2025gs,huang2025voyager,ren2025gen3c}; sparse trajectories offer intuitive motion control but carry little appearance information~\citep{wu2025draganything,zhang2025tora,geng2025motion,burgert2025go,gu2025diffusion,zhang2025flextraj}; meshes and 3D boxes provide explicit geometry but are either costly to obtain or too coarse for fine-grained deformation~\citep{liu2025shape,zhang2025i2v3d,wang2025cinemaster}. Hybrid representations combine background points with foreground Gaussian trajectories~\citep{zheng2026versecrafter}, but rely on separate primitives for different scene components. In contrast, our 4D voxels provide a unified volumetric primitive for both control and memory.

\subsection{Memory for Long Video Generation}

Long video generation relies on memory to preserve identity, layout, and visual details over extended horizons. Existing methods explore learnable or compressed temporal memory~\citep{dalal2025one,yu2026memlearner}, through mechanisms such as sparse attention routing~\citep{cai2025mixture}, frame packing~\citep{zhang2025packing}, learned history embeddings~\citep{zhang2025pretraining}, and KV memory management~\citep{yi2026worldkv}. While these approaches improve long-context efficiency and mitigate temporal drift, their memory is primarily organized in token or temporal space, without explicit correspondence to persistent 3D locations. This makes the stored information less spatially interpretable and provides limited guarantees of 3D consistency.

% Another line of work introduces geometry-aware memory to improve long-range consistency. Global retrieval methods select history frames using camera pose, depth, occupancy, or related geometric overlap~\citep{yu2025context,huang2025memory,li2025vmem}. These methods preserve rich image-level context for revisited views, but the retrieved frames remain global references and do not specify which local appearance should be reused at each spatial location. Local memory methods build point-cloud caches to establish 3D correspondences across frames~\citep{huang2025voyager,wu2026video}. However, such correspondences are typically defined over static scene regions, where camera motion reveals different views of the same geometry, while moving objects are not maintained as persistent memory units with their own temporal visibility and appearance. Recent latent-memory methods further store feature-level evidence instead of RGB observations~\citep{yu2026mosaicmem,wang2026latent}, but their memory units are often tied to the latent grid and may entangle local appearance with high-level semantics. In contrast, VoxelMem treats 4D voxels as persistent spatiotemporal memory units. Each voxel carries local patch-level appearance and evolves with its associated scene region or object, while the voxel field also serves as a geometric index for retrieving globally relevant history frames. This allows the memory to remain spatially interpretable, appearance-preserving, and applicable to both revisited backgrounds and moving objects.

Another line of work introduces geometry-aware memory for long-range consistency. Global retrieval methods select history frames using camera pose, depth, or geometric overlap~\citep{yu2025context,huang2025memory,li2025vmem}, but retain them as global references without location-specific appearance hints. Local methods establish 3D correspondences through point-cloud memory~\citep{huang2025voyager,wu2026video}, yet mainly target static scene regions. Recent latent-memory methods store feature-level evidence~\citep{yu2026mosaicmem,wang2026latent}, but their memory is tied to latent features rather than explicit spatial units. In contrast, VoxelMem uses persistent 4D voxels to carry local appearance while also indexing globally relevant history frames, supporting both revisited backgrounds and moving objects.

\section{Method}
\label{sec:method}
\begin{figure*}[t]
    \centering
    \includegraphics[width=1.0\textwidth]{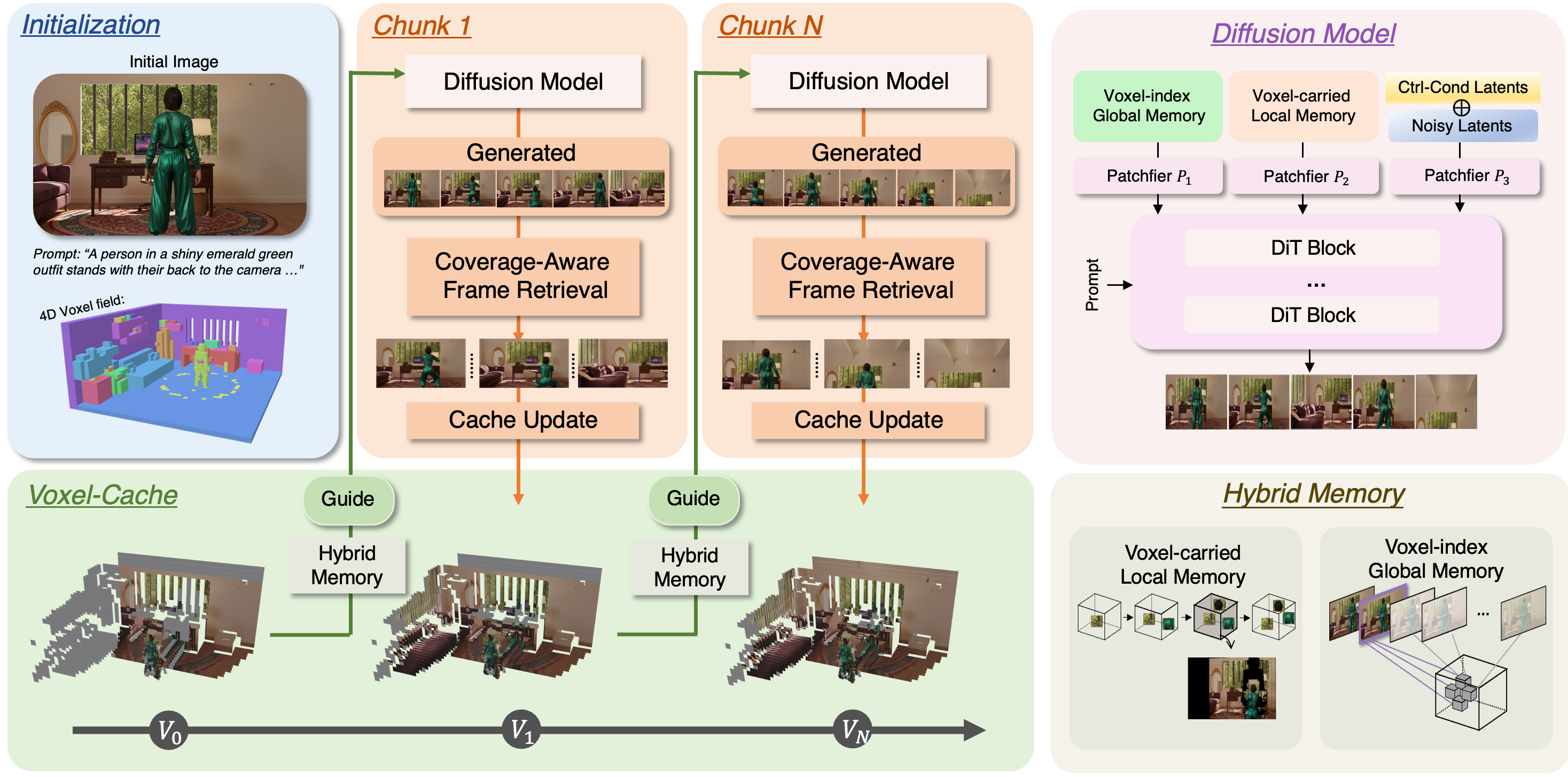}
    \caption{Overview of the VoxelMem framework.
Given an initial image and 4D voxel controls, VoxelMem generates videos chunk by chunk while updating a voxel cache.
For each target chunk, the voxel field provides voxel-indexed global memory for retrieving relevant frames and voxel-carried local memory for propagating patch-level appearance.
Both memory sources are injected into video model to improve long-range consistency under camera revisits and dynamic motion.
}
    \label{fig:overall}
    \vspace{-0.8em}
\end{figure*}

\subsection{Overview}
Given an initial image and a 4D voxel field, VoxelMem generates videos chunk by chunk while maintaining an updated voxel cache. Our focus is controllable generation from supplied geometry, rather than jointly constructing geometry during generation. The voxel field provides both control and memory: it guides generation through voxel control, retrieves history frames as voxel-indexed global memory, and propagates local appearance as voxel-carried local memory. Sec.~\ref{sec:voxel_representation} defines the voxel primitives, Sec.~\ref{sec:voxel_control} introduces voxel control, Sec.~\ref{sec:hybrid_memory} presents the hybrid memory scheme, and Sec.~\ref{sec:streaming} extends it to causal streaming with interleave-forcing.

\subsection{Voxel Primitives}
\label{sec:voxel_representation}

We represent a video with a set of voxel primitives that persist and evolve over time. Formally,
\begin{equation}
\mathcal{V}
=
\{(\Theta_{t,j}, s_j, \mathcal{M}_j)
\mid t=1,\ldots,T,\; j=1,\ldots,K\},
\end{equation}
where $j$ indexes a persistent voxel, $t$ denotes time, $s_j$ is its segmentation identity, and $\mathcal{M}_j$ is its local memory cache. Each voxel is represented at time $t$ by
\begin{equation}
\Theta_{t,j}
=
(\mu_{t,j}, d_{t,j}, v_{t,j}, h_{t,j}),
\end{equation}
where $\mu_{t,j}$ denotes the projected 2D center, $d_{t,j}$ specifies its depth, $v_{t,j}$ indicates visibility, and $h_{t,j}$ denotes the screen-space extent. Together, these time-varying states trace the voxel over time. Voxel sizes are configurable across a scene: we use coarser background voxels (e.g., 0.7 scene units) and finer foreground voxels (e.g., 0.3), depending on scene scale and object distance.

\subsection{Voxel as Control}
\label{sec:voxel_control}
We first render the target voxel states into a control condition.
For each target frame $t$, visible voxels are projected onto the image plane to form a color-coded canvas $C_t$, where each segmentation identity is assigned a unique fixed color and occlusions are resolved by depth order. Then we encode each canvas with the VAE and concatenate it with the noisy latents:
\begin{equation}
\tilde{z}_t =
{z}_t \oplus \mathrm{VAE}(C_t).
\end{equation}
where $\oplus$ denotes channel-wise concatenation. The concatenated latent $\tilde{z}_t$ is then patchified into denoising tokens $X_z$, which are later concatenated with memory tokens in Sec.~\ref{sec:hybrid_memory}.

\subsection{Voxel as Hybrid Memory}
\label{sec:hybrid_memory}
We build a hybrid memory from the voxel field: global memory $M_h$ retrieves relevant history frames, while local memory $M_v$ propagates voxel-carried appearance to target frames. 

% We generate long videos in a chunk-by-chunk manner. For each target generation window $\mathcal{T}$, the model needs both global context from previous frames and local geometry-aligned appearance guidance. We therefore build a hybrid memory from the shared 4D voxel field. The first component is a voxel-indexed global memory, denoted as $M_h$, which retrieves history frames that observe voxels relevant to the current target window. The second component is a voxel-carried local memory, denoted as $M_v$, which stores local RGBA patches on voxels and propagates them to the target frames according to voxel motion. Finally, $M_h$ and $M_v$ are injected into the video transformer through token-level concatenation, allowing denoising tokens to attend to both frame-level history context and geometry-aligned local memory.

\subsubsection{Voxel-Indexed Global Memory}

We retrieve global memory frames by using the voxel field as an index. For a target window $\mathcal{T}$ and history frames $\mathcal{H}$, each candidate frame $\tau \in \mathcal{H}$ covers the future-relevant voxels
\begin{equation}
\mathcal{C}(\tau)
=
\{j \mid v_{\tau,j}=1,\ \exists t\in\mathcal{T}, v_{t,j}=1\}.
\end{equation}
We select up to $K$ history frames that maximize voxel coverage:
\begin{equation}
\mathcal{H}^{*}
=
\arg\max_{\mathcal{S}\subset\mathcal{H},|\mathcal{S}|\le K}
\left|
\bigcup_{\tau\in\mathcal{S}}
\mathcal{C}(\tau)
\right|.
\end{equation}
The selected frames form the global memory
$M_h=\{I_\tau\mid \tau\in\mathcal{H}^{*}\}$,
favoring frames that cover reappearing objects and revisited scene regions. In practice, we additionally apply temporal weighting to favor recent frames while keeping voxel visibility as the primary retrieval criterion.

\subsubsection{Voxel-Carried Local Memory}
In addition to frame-level memory, each voxel maintains a local memory cache
\begin{equation}
\mathcal{M}_j=(p_j,\tau_j),
\end{equation}
where $p_j$ is the RGBA patch stored by voxel $j$ and $\tau_j$ is its source-frame timestamp.

When extracting patches from a history frame, visible voxels are processed from near to far to prevent farther voxels from capturing foreground appearance. Accordingly, $\mathrm{Crop}(I_\tau,\Theta_{\tau,j})$ extracts the projected support of voxel $j$ while excluding pixels already assigned to closer voxels, with the remaining visibility recorded in the alpha channel. The extracted patch is used to update the voxel cache whenever the cache is empty or $|\tau-\tau_j|>\Delta_{\mathrm{mem}}$:
\begin{equation}
\mathcal{M}_j
\leftarrow
(\mathrm{Crop}(I_{\tau},\Theta_{\tau,j}),\tau).
\end{equation}

The cached patch is then propagated along the trajectory of the same voxel. For each target frame, the warped patches are composited from far to near using depth and alpha, producing the voxel-carried local memory $M_v$ as geometry-aligned appearance guidance.

\subsubsection{Token-Concatenation Integration}

We inject the history-frame memory $M_h$ and voxel-carried local memory $M_v$ into the video transformer through token concatenation. Let $X_z$, $X_h$, and $X_v$ denote the patchified tokens of the noisy latent, history frames, and voxel-carried local memory, respectively. The transformer input is
\begin{equation}
X=[\bar{X}_h;X_z;\bar{X}_v],
\end{equation}
where $\bar{X}_h$ uses the dedicated temporal RoPE positions, while $\bar{X}_v$ shares the target temporal positions with $X_z$ and applies a spatial offset to distinguish local memory tokens.

% \subsubsection{Token-Concatenation Integration}

% After obtaining the history-frame memory $M_h$ and voxel-carried local memory $M_v$, we inject both memory sources into the video transformer by token concatenation. Let $X_z$, $X_h$, and $X_v$ denote the patchified tokens of the noisy latent, history-frame memory, and voxel-carried local memory, respectively.

% For history-frame memory, we reuse the last $K$ temporal RoPE frequencies before the target window:
% \begin{equation}
% \mathrm{RoPE}(X_h)
% =
% \mathrm{RoPE}_{3D}(t=-K,\ldots,-1,h,w).
% \end{equation}
% For voxel-carried local memory, we use the same temporal coordinates as the target window, but apply a spatial offset to distinguish memory tokens from noisy latent tokens:
% \begin{equation}
% \mathrm{RoPE}(X_v)
% =
% \mathrm{RoPE}_{3D}(t,h+\Delta_h,w),
% \quad \Delta_h=H.
% \end{equation}
% The noisy latent tokens use the original target-window coordinates:
% \begin{equation}
% \mathrm{RoPE}(X_z)
% =
% \mathrm{RoPE}_{3D}(t,h,w).
% \end{equation}

% The final transformer input is
% \begin{equation}
% X=[\bar{X}_h;X_z;\bar{X}_v],
% \end{equation}
% where $\bar{X}_h$ and $\bar{X}_v$ denote memory tokens with their corresponding RoPE assignments. Only the denoising-token outputs are kept after the transformer. This design allows the model to attend to both frame-level history memory and voxel-carried local memory, while RoPE assignments separate their positional roles.

\subsection{Extension to Streaming Long Video}
\label{sec:streaming}

To support low-latency streaming, we extend VoxelMem to a causal autoregressive model following the self-forcing strategy of LongLive~\citep{yang2025longlive}. The bidirectional generator is distilled with a DMD-based objective, where each block is generated from previously generated video states and supervision is applied only to the current block. 

For voxel-carried local memory, we introduce interleave-forcing. Given a streaming block $b$ with video tokens $\mathbf{x}_b=\{x_{b,i}\}_{i=1}^{F}$ and local-memory tokens $\mathbf{v}_b=\{v_{b,i}\}_{i=1}^{F}$, we interleave them by:
\begin{equation}
\mathbf{s}_b
=
[x_{b,1},v_{b,1},\ldots,x_{b,F},v_{b,F}].
\end{equation}
Since local-memory tokens are frame-specific, they are used only for the current block and are not retained in the streaming cache; instead, we keep a video-only cache, $\mathrm{Cache}_b=\mathrm{KV}(\mathbf{x}_b)$, which avoids unnecessary KV growth while keeping local memory aligned with the current voxel state.

\begin{figure*}[t]
    \centering
    \includegraphics[width=1.0\textwidth]{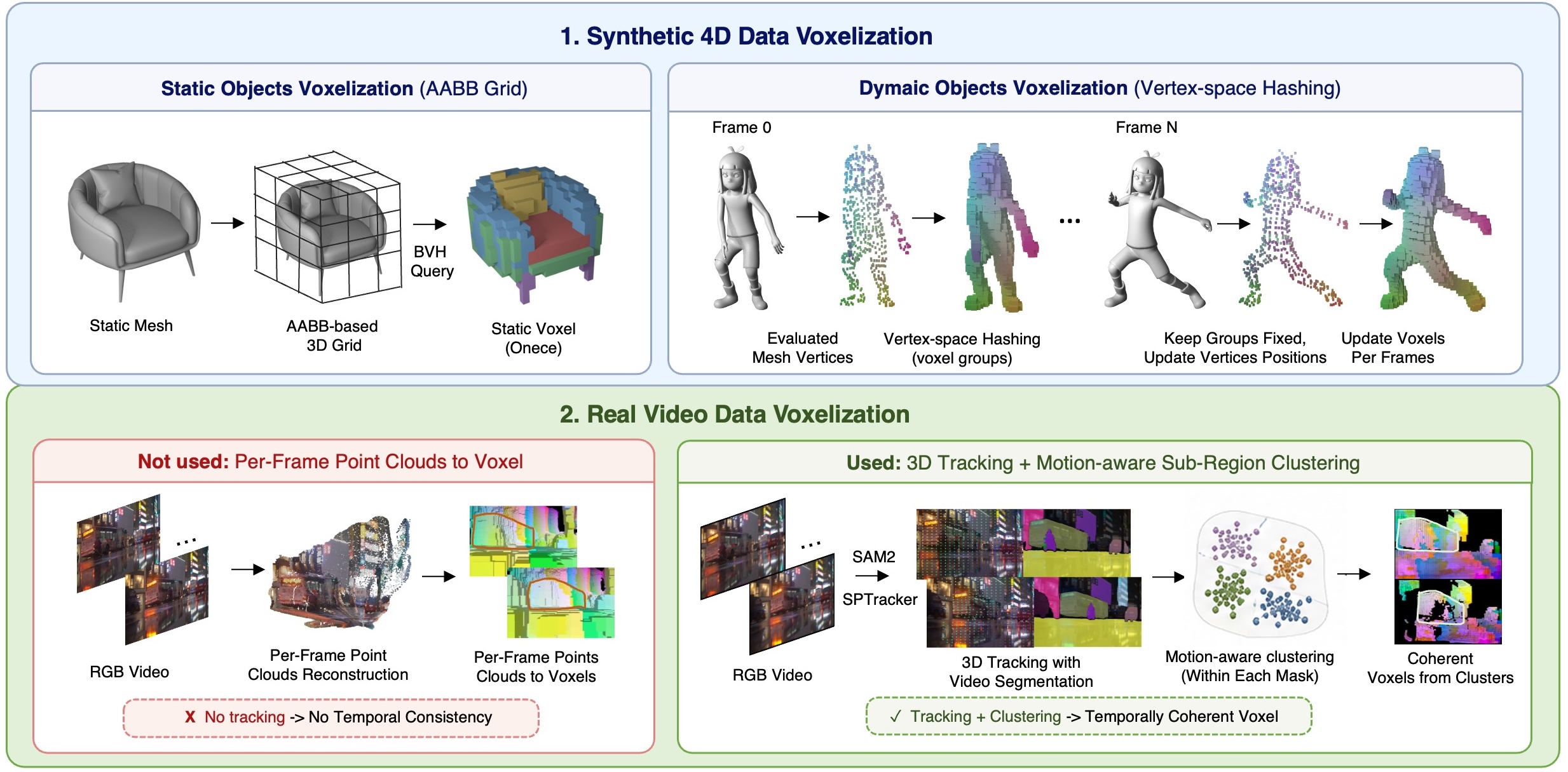}
    \caption{Overview of the video-voxel data construction pipeline. Synthetic scenes provide accurate 4D voxels through static mesh voxelization and dynamic vertex-space hashing. Real videos are converted into voxel-like primitives by combining 3D tracking, segmentation, and motion-aware clustering. Both sources are unified as paired RGB videos and 4D voxels for training. }
    \label{fig:voxelization}
    \vspace{-0.8em}
\end{figure*}

\section{Dataset Construction}
\label{sec:data}
We construct paired video--voxel data from both real-world videos and synthetic rendered scenes.
The two sources are complementary: real videos provide realistic appearance
and motion, while synthetic scenes provide accurate and  consistent geometry.

\paragraph{Real-world data.} For real-world videos, we first obtain object and region segmentation using
SAM2~\citep{ravi2024sam} and estimate long-range 3D point trajectories using
SpatialTracker~\citep{xiao2024spatialtracker}. Tracking is particularly
important for dynamic regions, as it provides temporally consistent
correspondences for objects that move or deform over time.

We convert tracked points into voxel-like primitives through motion-aware
clustering within each segmentation region. For tracked points $i$ and $j$,
we define their distance as
\begin{equation}{D_{ij}
=
\operatorname{Std}_{t \in \Omega_{ij}}
\left(
\|\mathbf{p}_i^t-\mathbf{p}_j^t\|_2
\right)
+
\lambda
\|\mathbf{p}_i^0-\mathbf{p}_j^0\|_2,}\end{equation}
where $\Omega_{ij}$ denotes the frames in which both points are visible.
The first term measures the temporal variation of their relative distance and
therefore favors points that move coherently, while the second term encourages
spatially nearby points to be grouped together.

Clustering is performed within
segmentation regions to avoid merging points from different object instances. A granularity factor controls the clustering resolution, allowing the same
pipeline to produce primitives ranging from coarse instance-level regions to
fine point-level structures. Each resulting cluster is converted into a voxel
primitive according to its spatial center and extent.

\paragraph{Synthetic data.}For synthetic training data, we collect more than a dozen Blender scenes and
hundreds of animated characters. Static meshes are voxelized using an
axis-aligned bounding-box (AABB) grid with BVH-based occupancy queries.
For dynamic objects, we construct persistent vertex groups whose membership
remains fixed throughout the animation, producing temporally coherent voxel
trajectories as the underlying mesh deforms.

We render each scene under randomized HDR environments and smooth camera
trajectories, and export the RGB video, voxel trajectories, and camera
parameters. The resulting synthetic data provide accurate geometry that complements the noisier geometry estimated from
real-world videos.

% Through this process, real data provides realistic appearance and motion diversity, while synthetic data provides accurate geometry, controllable motion, and clean temporal correspondence. Both sources are normalized into the same video-voxel representation for training the voxel-controlled video model.

\section{Experiments}

\subsection{Experiment Settings}

\paragraph{Data and Implementation Details.}
For training, we use around 40K real-world videos from VideoPainter~\citep{bian2025videopainter} and Sekai~\citep{li2025sekai}, together with 40K CG-synthetic video--voxel pairs. For evaluation, we construct VM-4D, a revisit benchmark covering both same-pose and different-pose revisits. We also evaluate general image-to-video quality on SpatialViD datasets~\citep{wang2025spatialvid} filtered following Versecrafter~\citep{zheng2026versecrafter}. We train bidirectional Wan2.2~\citep{wan2025wan} models at 5B and 14B scales and further distill the 5B model for streaming generation. We set $K=3$ for global memory retrieval. The median number of visible voxels per frame in CG cases is 1,149, while real-world data contain at most 4,900 voxels per frame. Voxel sizes are configurable according to scene scale and object distance, with coarser voxels for backgrounds and finer ones for foreground objects. Patches do not use a fixed resolution; their spatial dimensions follow the voxel's projected support in the source image.

\paragraph{Baselines.}
We compare with geometry-aware control methods, including FlexTraj~\citep{zhang2025flextraj} and VerseCrafter~\citep{zheng2026versecrafter}, and long-video generation methods, including Matrix-Game3~\citep{wang2026matrix}, Spmem~\citep{wu2026video}, and LiveWorld~\citep{duan2026liveworld}.

\paragraph{Metrics.}
We evaluate revisit consistency using PSNR, SSIM, and LPIPS~\citep{zhang2018unreasonable}, geometric control using depth RMSE (D-RMSE)~\citep{eigen2014depth}, and video consistency using foreground/background CLIP-I~\citep{radford2021learning}. We additionally report VBench-I2V results on eight quality and consistency dimensions, with the overall score computed as their average. \textcolor{black}{We also report CLIP-I$_0$, comparing each frame's foreground with the first-frame foreground to measure dynamic foreground appearance consistency.}

\begin{figure}[t]
    \centering
    \includegraphics[width=1.0\textwidth]{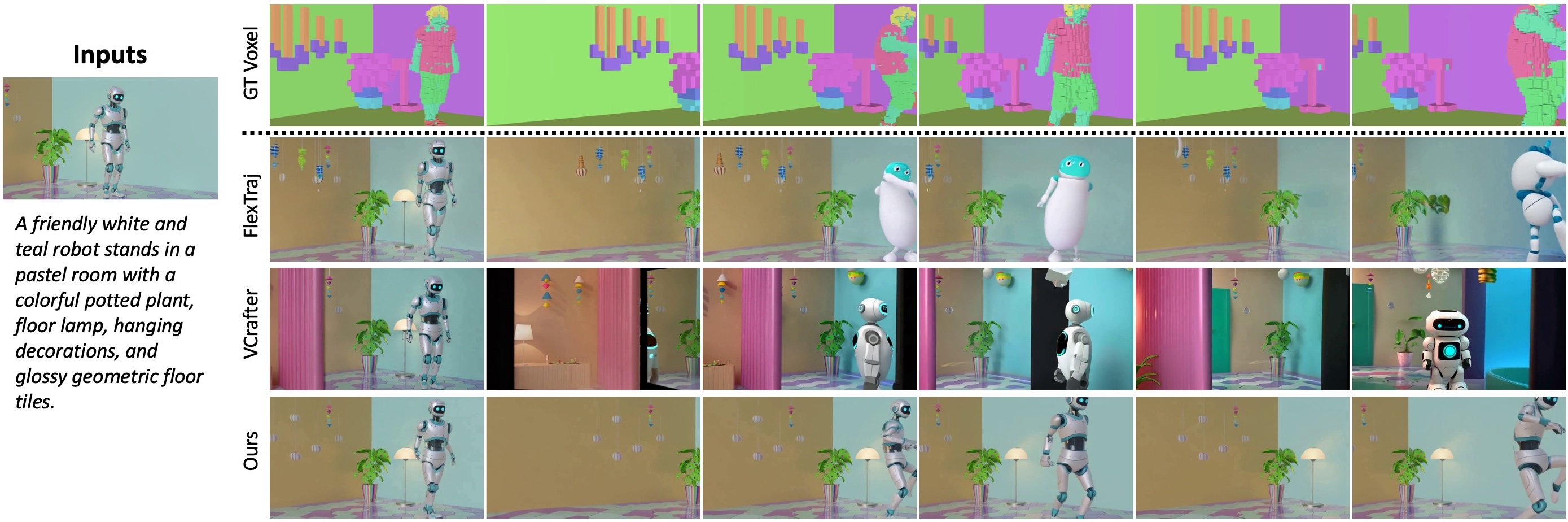}
    \caption{Qualitative comparison with 4D control baselines. Compared with FlexTraj~\citep{zhang2025flextraj} and VerseCrafter~\citep{zheng2026versecrafter}, VoxelMem better preserves foreground identity and background when the camera moves away/returns, benefiting from voxel-based hybrid memory.}
    \label{fig:comp_4d_control}

\end{figure}

\begin{figure}[t]
    \centering
    \includegraphics[width=1.0\textwidth]{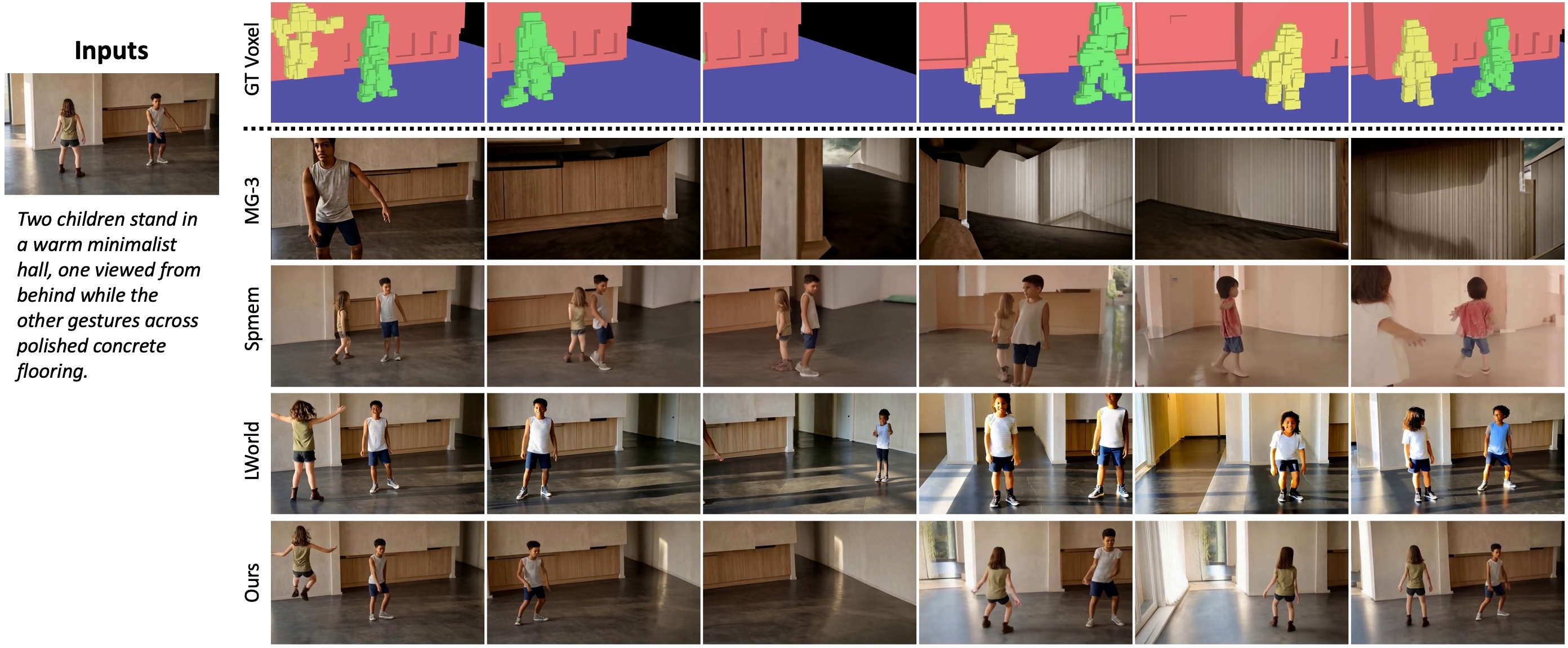}
    \caption{Qualitative comparison with long video generation baselines. MG-3~\citep{wang2026matrix} lacks precise camera and object control, while Spmem~\citep{wu2026video} and LWorld~\citep{duan2026liveworld} struggle with dynamic foregrounds. VoxelMem better preserves scene structure and foreground identity through unified 4D voxel control and memory.}
    \label{fig:comp_wm}

\end{figure}

\begin{table}[t]
\centering
\caption{Quantitative comparison on the VM-4D revisit benchmark.
We report bidirectional 5B/14B and distilled 5B streaming models. VoxelMem performs best in both revisit settings, with stronger background recovery, appearance consistency, and control. Second best in orange. CLIP-I$_0$ measures dynamic foreground appearance consistency by comparing each frame's foreground with the first-frame foreground. The CLIP-I (fg/bg) measures consecutive-frame consistency.}

\label{tab:comparison}
\scriptsize
\setlength{\tabcolsep}{2.5pt}
\renewcommand{\arraystretch}{0.9}
\resizebox{\linewidth}{!}{
\begin{tabular}{l|cc|cc|cc|cc|cc|c|cc|cc|c}
\toprule
& \multicolumn{11}{c|}{Same Pose Revisit ($A \to B \to A \to B \to A$)}
& \multicolumn{5}{c}{Different Pose Revisit} \\
\cmidrule(lr){2-12}\cmidrule(lr){13-17}
& \multicolumn{2}{c|}{PSNR$_{bg}\uparrow$}
& \multicolumn{2}{c|}{SSIM$_{bg}\uparrow$}
& \multicolumn{2}{c|}{LPIPS$_{bg}\downarrow$}
& \multicolumn{2}{c|}{D-RMSE$\downarrow$}
& \multicolumn{2}{c|}{CLIP-I$\uparrow$}
& \textcolor{black}{CLIP-I$_0\uparrow$}
& \multicolumn{2}{c|}{D-RMSE$\downarrow$}
& \multicolumn{2}{c|}{CLIP-I$\uparrow$}
& \textcolor{black}{CLIP-I$_0\uparrow$} \\
\cmidrule(lr){2-3}\cmidrule(lr){4-5}\cmidrule(lr){6-7}\cmidrule(lr){8-9}\cmidrule(lr){10-11}\cmidrule(lr){13-14}\cmidrule(lr){15-16}
& RetA & RetB & RetA & RetB & RetA & RetB & fg & bg & fg & bg & \textcolor{black}{fg} & fg & bg & fg & bg & \textcolor{black}{fg} \\
\midrule
FlexTraj (5B)
& 15.90 & 17.90
& 0.585 & 0.575
& 0.371 & 0.314
& 0.228 & \textcolor{secondbest}{0.162}
& 0.908 & 0.908
& \textcolor{black}{0.768} & 0.265 & 0.172
& 0.849 & 0.857 & \textcolor{black}{0.815} \\

VCrafter (14B)
& 11.94 & 13.50
& 0.459 & 0.416
& 0.554 & 0.550
& 0.360 & 0.255
& 0.879 & 0.817
& \textcolor{black}{0.745} & 0.364 & 0.230
& 0.823 & 0.802 & \textcolor{black}{0.786} \\

Spmem (5B)
& 13.95 & 14.73
& 0.604 & 0.664
& 0.544 & 0.538
& 0.338 & 0.211
& 0.886 & 0.816
& \textcolor{black}{0.738} & 0.371 & 0.209
& 0.819 & 0.807 & \textcolor{black}{0.775} \\

MG-3 (5B)
& 13.48 & 16.26
& 0.487 & 0.475
& 0.484 & 0.403
& 0.422 & 0.246
& 0.873 & 0.891
& \textcolor{black}{0.733} & 0.479 & 0.273
& 0.817 & 0.830 & \textcolor{black}{0.737} \\

LWorld (14B)
& 17.27 & 14.99
& 0.566 & 0.485
& 0.300 & 0.374
& 0.234 & 0.196
& 0.917 & 0.881
& \textcolor{black}{0.765} & 0.257 & 0.191
& 0.844 & 0.834 & \textcolor{black}{0.809} \\

\midrule

Ours-5B (Streaming)
& 21.25 & 21.35
& 0.654 & 0.667
& 0.217 & 0.189
& 0.232 & 0.165
& 0.934 & 0.925
& \textcolor{black}{0.783} & 0.262 & \textcolor{secondbest}{0.169}
& \textcolor{secondbest}{0.867} & 0.857 & \textcolor{black}{0.833} \\

Ours-5B
& \textcolor{secondbest}{21.87}
& \textcolor{secondbest}{24.44}
& \textcolor{secondbest}{0.697}
& \textcolor{secondbest}{0.714}
& \textcolor{secondbest}{0.185}
& \textcolor{secondbest}{0.140}
& \textcolor{secondbest}{0.226}
& \textbf{0.161}
& \textcolor{secondbest}{0.937}
& \textcolor{secondbest}{0.942}
& \textcolor{secondbest}{0.787} & \textcolor{secondbest}{0.256}
& \textbf{0.166}
& \textbf{0.869}
& \textcolor{secondbest}{0.877} & \textcolor{black}{\textbf{0.837}} \\

Ours-14B
& \textbf{24.12}
& \textbf{26.29}
& \textbf{0.766}
& \textbf{0.790}
& \textbf{0.147}
& \textbf{0.116}
& \textbf{0.223}
& 0.165
& \textbf{0.939}
& \textbf{0.944}
& \textcolor{black}{\textbf{0.788}} & \textbf{0.253}
& \textbf{0.166}
& \textbf{0.869}
& \textbf{0.881} & \textcolor{secondbest}{0.835} \\

\bottomrule
\end{tabular}
}
\end{table}

\begin{table}[t]
\centering
\caption{VBench-I2V evaluation on SpatialViD.
Overall is the average of the eight dimensions.}
\label{tab:vbench_i2v}
\resizebox{\linewidth}{!}{%
\begin{tabular}{lccccccccc}
\toprule
Method & Imaging & Aesthetic & Dynamic & Motion & BG Cons. & Subj. Cons. & I2V BG & I2V Subj. & Overall \\
\midrule
FlexTraj (5B) & 0.6745 & 0.5025 & \textbf{0.6844} & \textbf{0.9919} & 0.9435 & 0.9520 & 0.9865 & 0.9873 & 0.8403 \\
VCrafter (14B) & 0.7098 & 0.4958 & 0.5400 & 0.9907 & \textbf{0.9466} & 0.9447 & 0.9864 & 0.9867 & 0.8251 \\
LWorld (14B)    & \textbf{0.7377} & \textbf{0.5338} & 0.6711 & 0.9886 & 0.9233 & 0.9356 & 0.9650 & 0.9695 & 0.8406 \\
Ours-14B     & 0.7137 & 0.4990 & \textbf{0.6844} & 0.9915 & 0.9429 & \textbf{0.9532} & \textbf{0.9884} & \textbf{0.9898} & \textbf{0.8454} \\
\bottomrule
\end{tabular}%
}
\end{table}

\begin{table}[t]
\centering
\caption{Quantitative Ablation Study.
All variants use the bidirectional 5B model.
Removing either global or local memory degrades performance, while channel-concatenated injection and latent-patch memory are less effective than our default design.
The full model performs the best. }
\label{tab:ablation}
\scriptsize
\setlength{\tabcolsep}{2.5pt}
\renewcommand{\arraystretch}{0.9}
\resizebox{\linewidth}{!}{
\begin{tabular}{l|cc|cc|cc|cc|cc|c|cc|cc|c}
\toprule
& \multicolumn{11}{c|}{Same Pose Revisit ($A \to B \to A \to B \to A$)}
& \multicolumn{5}{c}{Different Pose Revisit} \\
\cmidrule(lr){2-12}\cmidrule(lr){13-17}
& \multicolumn{2}{c|}{PSNR$_{bg}\uparrow$}
& \multicolumn{2}{c|}{SSIM$_{bg}\uparrow$}
& \multicolumn{2}{c|}{LPIPS$_{bg}\downarrow$}
& \multicolumn{2}{c|}{D-RMSE$\downarrow$}
& \multicolumn{2}{c|}{CLIP-I$\uparrow$}
& \textcolor{black}{CLIP-I$_0\uparrow$}
& \multicolumn{2}{c|}{D-RMSE$\downarrow$}
& \multicolumn{2}{c|}{CLIP-I$\uparrow$}
& \textcolor{black}{CLIP-I$_0\uparrow$} \\
\cmidrule(lr){2-3}\cmidrule(lr){4-5}\cmidrule(lr){6-7}\cmidrule(lr){8-9}\cmidrule(lr){10-11}\cmidrule(lr){13-14}\cmidrule(lr){15-16}
& RetA & RetB & RetA & RetB & RetA & RetB & fg & bg & fg & bg & \textcolor{black}{fg} & fg & bg & fg & bg & \textcolor{black}{fg} \\
\midrule
CC-Only Inject      & 18.92 & 20.45 & 0.656 & 0.629 & 0.276 & 0.245 & 0.285 & 0.191 & 0.917 & 0.915 & \textcolor{black}{0.769} & 0.294 & 0.187 & 0.856 & 0.859 & \textcolor{black}{0.822} \\
w/o GlobalMem   & 21.08 & 23.25 & 0.686 & 0.701 & 0.218 & 0.179 & 0.228 & 0.162 & 0.934 & 0.933 & \textcolor{black}{0.784} & 0.261 & 0.169 & 0.864 & 0.872 & \textcolor{black}{0.836} \\
w/o LocalMem    & 17.59 & 20.61 & 0.620 & 0.642 & 0.308 & 0.241 & 0.232 & 0.161 & 0.929 & 0.929 & \textcolor{black}{0.781} & 0.271 & 0.174 & 0.859 & 0.861 & \textcolor{black}{0.823} \\
w/ LatentPatch    & 18.34 & 19.83 & 0.621 & 0.601 & 0.290 & 0.255 & 0.266 & 0.179 & 0.922 & 0.914 & \textcolor{black}{0.775} & 0.291 & 0.183 & 0.857 & 0.857 & \textcolor{black}{0.827} \\
\midrule
Ours-5B      & \textbf{21.87} & \textbf{24.44} & \textbf{0.697} & \textbf{0.714} & \textbf{0.185} & \textbf{0.140} & \textbf{0.226} & \textbf{0.161} & \textbf{0.937} & \textbf{0.942} & \textcolor{black}{\textbf{0.787}} & \textbf{0.256} & \textbf{0.166} & \textbf{0.869} & \textbf{0.877} & \textcolor{black}{\textbf{0.837}} \\
\bottomrule
\end{tabular}
}
\end{table}

\subsection{Qualitative Comparison}

Fig.~\ref{fig:comp_4d_control} and Fig.~\ref{fig:comp_wm} compare our method with existing 4D control and long video generation baselines. In Fig.~\ref{fig:comp_4d_control}, the camera moves out of the scene and later moves back to previously observed regions. FlexTraj~\citep{zhang2025flextraj} can follow sparse motion cues, but it does not maintain explicit long-term memory. As a result, the robot appearance changes significantly after each revisit. VerseCrafter~\citep{zheng2026versecrafter} also suffers from identity drift, and its foreground control is unstable because it represents the foreground object with coarse Gaussian primitives. In contrast, our method stores local appearance in voxel memory and retrieves history frames by future voxel coverage, allowing the robot and the background layout to remain consistent.

Fig.~\ref{fig:comp_wm} compares long video generation baselines. MG-3~\citep{wang2026matrix} provides interactive control through keyboard actions, but such control does not precisely determine camera speed, target viewpoint, or character pose. It therefore fails to return to the same spatial location. Spmem~\citep{wu2026video} improves long-range generation with memory, but it cannot control foreground objects reliably and its visual quality degrades as the video becomes longer. LWorld~\citep{duan2026liveworld} uses point-cloud memory, but its performance depends on dense and well-aligned point clouds. Even when we lift our voxels into dense point clouds, point-based memory still struggles with unaligned foreground motion and dynamic objects. Our voxel representation provides a more stable control and memory interface, preserving both scene layout and foreground identity during revisit.

\subsection{Quantitative Comparison}

Table~\ref{tab:comparison} shows that our 14B model achieves the best overall performance across both revisit settings. In same-pose revisits, it substantially improves PSNR to 24.12/26.29 and SSIM to 0.766/0.790 at RetA/RetB, while reducing LPIPS to 0.147/0.116. It also achieves the highest dynamic foreground appearance consistency (CLIP-I$_0$, 0.788). The 5B bidirectional and streaming variants remain competitive with larger baselines, with the bidirectional 5B model reaching 21.87/24.44 PSNR and 0.787 CLIP-I$_0$. Under different-pose revisits, our 5B model achieves the highest CLIP-I$_0$ (0.837). The 14B model also achieves the lowest different-pose D-RMSE (0.253/0.166).

Table~\ref{tab:vbench_i2v} further reports VBench-I2V results on 450 SpatialViD videos. Our method achieves the best overall score (0.8454), outperforming all baselines. It achieves the strongest subject consistency (0.9532) and I2V consistency (0.9884/0.9898 for background/subject), indicating that the proposed voxel-based control and memory improve foreground identity and consistency. The slight gaps in imaging and aesthetic quality may partly stem from the larger proportion of synthetic training data.

We further evaluate on DAVIS~\citep{pont20172017} and RealEstate10K~\citep{zhou2018stereo}, achieving the best PSNR, SSIM, LPIPS, DINO-I, and FVD on both datasets, with competitive CLIP-I (measuring consecutive frames consistency). Together with the lowest trajectory, rotation, and translation errors, these results indicate stronger consistency with the reference videos, higher visual quality, and better motion alignment. Detailed results and metric definitions are provided in Appendix~\ref{sec:more_benchmarks} and Table~\ref{tab:public_benchmarks}.

\begin{figure*}[t]
    \centering
    \includegraphics[width=1.0\textwidth]{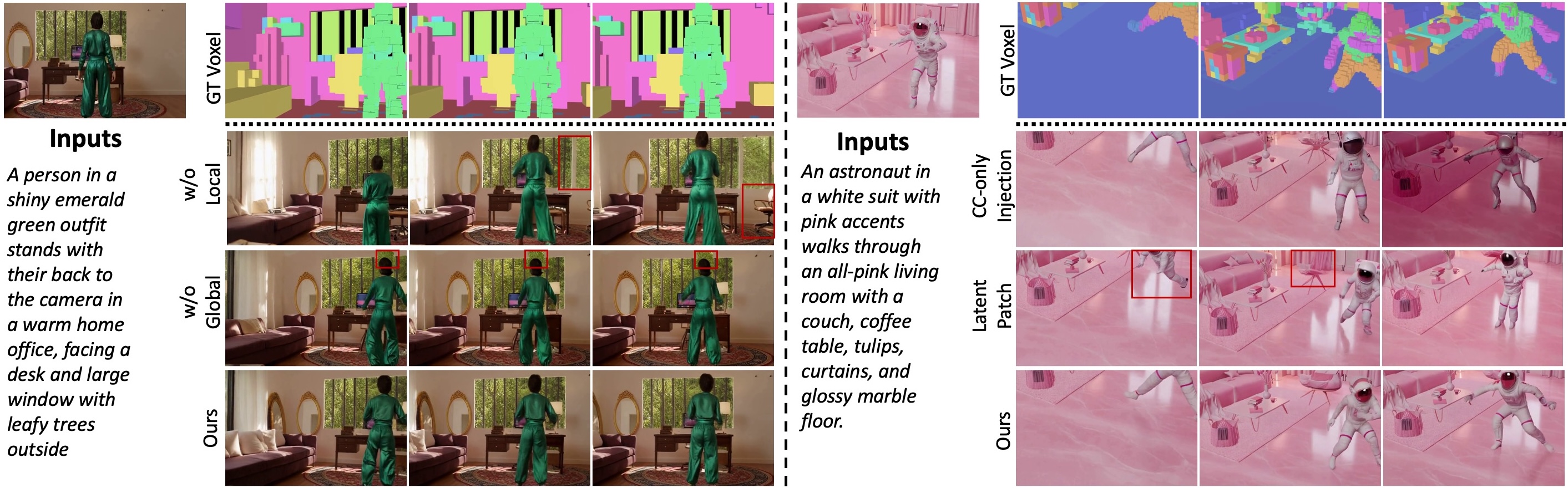}
  \caption{Qualitative Ablation study. Removing either global or local memory weakens appearance preservation and revisit consistency, while channel-concatenated injection and latent-patch memory introduce more visible artifacts. The full design achieves the most stable long-video generation. }
    \label{fig:ablation}
\end{figure*}

\subsection{Ablation Study}
\textbf{Memory design.} 
Removing either global or local memory consistently degrades the quantitative results in Table~\ref{tab:ablation} and the revisit quality in Fig.~\ref{fig:ablation}. Without global memory, the model lacks holistic historical references, leading to a visible reconstruction artifact, e.g. the region above the person's head. Without local memory, appearance is no longer explicitly anchored to the corresponding voxels, causing the background to change noticeably after revisiting the same region. These results show that global and local memory provide scene-level and voxel-aligned appearance cues.

\textbf{Condition injection.}
Replacing sequence concatenation with channel concatenation leads to lower
scores in Table~\ref{tab:ablation} and more visible appearance errors in
Fig.~\ref{fig:ablation}. Channel concatenation mixes memory features with the
spatial input early in the network, which can weaken their role as explicit
historical references. In contrast, sequence-concatenated memory tokens remain
directly accessible through attention, making long-range appearance retrieval
more effective.

\textbf{Memory Encoding.}
Using latent patches instead of image patches degrades performance in
Table~\ref{tab:ablation} and introduces more artifacts in
Fig.~\ref{fig:ablation}. Latent patches compress richer semantic and contextual
information into a lower-resolution representation, making their features less
locally aligned with individual image regions. Directly warping such compressed
features can therefore propagate mismatched content and distort local appearance.
In contrast, image-space patches retain more explicit pixel-level details and
provide a more stable representation for voxel-carried memory.

\section{Conclusion and Limitations}

We introduced \emph{VoxelMem}, a framework for controllable video generation with 4D voxel control and memory. Voxel primitives encode geometry, visibility, identity, and local appearance, serving as both control signals and persistent memory. Our hybrid memory propagates local appearance while retrieving global history frames, improving consistency under object and scene revisits. We further extend VoxelMem to streaming generation and build a unified real-and-synthetic video-voxel data pipeline. Experiments demonstrate improved long-range consistency and controllability.

% Our formulation does not explicitly model transparent surfaces or voxel fusion. For transparent objects, voxel-carried patches may contain background content seen through the surface, causing entangled memory and interfering with objects behind it. Moreover, appearance changes are not transferred when voxels merge. For example, when a red liquid merges into a pool, the geometry may evolve correctly while its color is not propagated. Future work could better model transparency and appearance transfer during voxel interactions.

% We introduced \emph{VoxelMem}, a framework for controllable video generation with 4D voxel control and persistent memory. By combining voxel-guided control with global and local memory, VoxelMem improves long-term consistency under scene revisits and dynamic motion. We further support streaming generation with interleave-forcing. Experiments demonstrate strong controllability and long-range consistency.

VoxelMem still has limitations in handling transparency and voxel merging. Transparent surfaces may entangle voxel memory with background content seen through the surface, while voxel merging does not explicitly propagate appearance changes, e.g., color transfer, across interacting regions. Future work could better model these effects for more robust dynamic scene generation.

% We introduced \emph{VoxelMem}, a framework for controllable video generation with 4D voxel control and memory. VoxelMem represents dynamic scenes with voxel primitives encoding geometry, visibility, segmentation identity, and local appearance, serving as both control signals and persistent memory carriers. We developed a hybrid memory mechanism that propagates voxel-carried local appearance and retrieves global history frames, improving consistency when objects or scene regions reappear. We further extend voxel memory to streaming generation with interleave-forcing and construct a unified real-and-synthetic video-voxel data pipeline. Experiments show that VoxelMem achieves stronger long-range consistency and controllability than existing baselines.

% Our formulation does not explicitly model transparent surfaces or voxel fusion. Local memory assumes that an image patch within a voxel support can be stored and propagated as the voxel's appearance. For transparent objects such as glass, however, the patch may also contain content seen through the surface. Propagating such entangled appearance can incorrectly preserve previous observations and interfere with objects behind the glass. In addition, VoxelMem allows voxels to appear or disappear over time but does not model appearance transfer when voxels merge. For example, when a red liquid merges into a pool, the geometry may evolve correctly while the color change is not propagated to the pool. Future work could better handle transparency and appearance transfer during voxel interactions.

\begin{figure*}[h]
    \centering
    \includegraphics[width=1.0\textwidth]{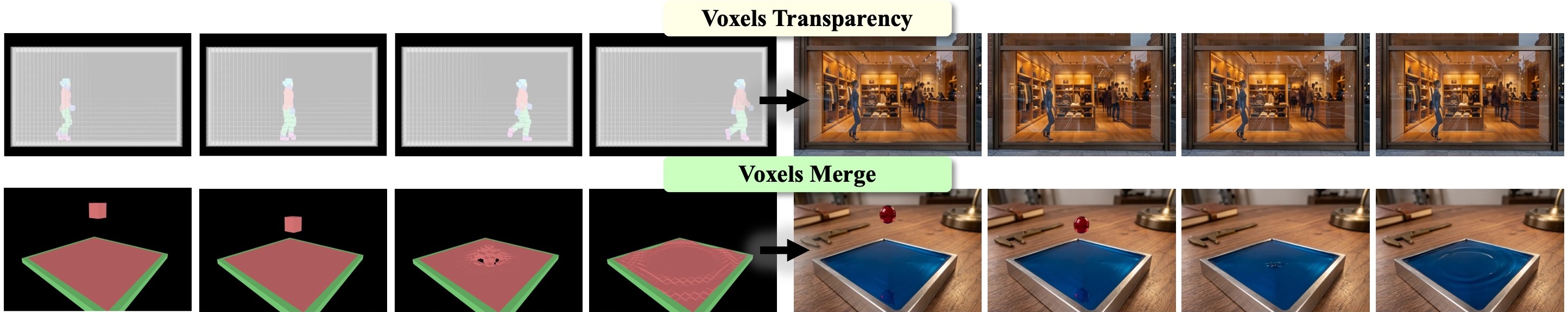}
  \caption{
Limitations. Transparent surfaces may entangle memory with background content, suppressing motion behind them. Voxel merging may fail to propagate appearance changes.
}
    \label{fig:limit}
\end{figure*}

\bibliography{main}

@article{zhang2025pretraining,
  title={Pretraining Frame Preservation in Autoregressive Video Memory Compression},
  author={Zhang, Lvmin and Cai, Shengqu and Li, Muyang and Zeng, Chong and Lu, Beijia and Rao, Anyi and Han, Song and Wetzstein, Gordon and Agrawala, Maneesh},
  journal={arXiv preprint arXiv:2512.23851},
  year={2025}
}

@article{cai2025mixture,
  title={Mixture of contexts for long video generation},
  author={Cai, Shengqu and Yang, Ceyuan and Zhang, Lvmin and Guo, Yuwei and Xiao, Junfei and Yang, Ziyan and Xu, Yinghao and Yang, Zhenheng and Yuille, Alan and Guibas, Leonidas and others},
  journal={arXiv preprint arXiv:2508.21058},
  year={2025}
}

@inproceedings{panerati2021learning,
  title={Learning to fly—a gym environment with pybullet physics for reinforcement learning of multi-agent quadcopter control},
  author={Panerati, Jacopo and Zheng, Hehui and Zhou, SiQi and Xu, James and Prorok, Amanda and Schoellig, Angela P},
  booktitle={2021 IEEE/RSJ International Conference on Intelligent Robots and Systems (IROS)},
  pages={7512--7519},
  year={2021},
  organization={IEEE}
}

@inproceedings{dalal2025one,
  title={One-minute video generation with test-time training},
  author={Dalal, Karan and Koceja, Daniel and Xu, Jiarui and Zhao, Yue and Han, Shihao and Cheung, Ka Chun and Kautz, Jan and Choi, Yejin and Sun, Yu and Wang, Xiaolong},
  booktitle={Proceedings of the Computer Vision and Pattern Recognition Conference},
  pages={17702--17711},
  year={2025}
}

@article{zhang2025packing,
  title={Packing input frame context in next-frame prediction models for video generation},
  author={Zhang, Lvmin and Agrawala, Maneesh},
  journal={arXiv e-prints},
  pages={arXiv--2504},
  year={2025}
}

@inproceedings{li2025vmem,
  title={Vmem: Consistent interactive video scene generation with surfel-indexed view memory},
  author={Li, Runjia and Torr, Philip and Vedaldi, Andrea and Jakab, Tomas},
  booktitle={Proceedings of the IEEE/CVF International Conference on Computer Vision},
  pages={25690--25699},
  year={2025}
}

@article{duan2026liveworld,
  title={Liveworld: Simulating out-of-sight dynamics in generative video world models},
  author={Duan, Zicheng and Xia, Jiatong and Zhang, Zeyu and Zhang, Wenbo and Zhou, Gengze and Gou, Chenhui and He, Yefei and Chen, Feng and Zhang, Xinyu and Liu, Lingqiao},
  journal={arXiv preprint arXiv:2603.07145},
  year={2026}
}

@article{huang2025memory,
  title={Memory forcing: Spatio-temporal memory for consistent scene generation on minecraft},
  author={Huang, Junchao and Hu, Xinting and Han, Boyao and Shi, Shaoshuai and Tian, Zhuotao and He, Tianyu and Jiang, Li},
  journal={arXiv preprint arXiv:2510.03198},
  year={2025}
}

@article{xiao2026worldmem,
  title={Worldmem: Long-term consistent world simulation with memory},
  author={Xiao, Zeqi and Lan, Yushi and Zhou, Yifan and Ouyang, Wenqi and Yang, Shuai and Zeng, Yanhong and Pan, Xingang},
  journal={Advances in Neural Information Processing Systems},
  volume={38},
  pages={49632--49652},
  year={2026}
}

@article{wu2026video,
  title={Video world models with long-term spatial memory},
  author={Wu, Tong and Yang, Shuai and Po, Ryan and Xu, Yinghao and Liu, Ziwei and Lin, Dahua and Wetzstein, Gordon},
  journal={Advances in Neural Information Processing Systems},
  volume={38},
  pages={49371--49393},
  year={2026}
}

@article{yu2024viewcrafter,
  title={Viewcrafter: Taming video diffusion models for high-fidelity novel view synthesis},
  author={Yu, Wangbo and Xing, Jinbo and Yuan, Li and Hu, Wenbo and Li, Xiaoyu and Huang, Zhipeng and Gao, Xiangjun and Wong, Tien-Tsin and Shan, Ying and Tian, Yonghong},
  journal={arXiv preprint arXiv:2409.02048},
  year={2024}
}

@article{zhang2025flextraj,
  title={FlexTraj: Image-to-Video Generation with Flexible Point Trajectory Control},
  author={Zhang, Zhiyuan and Wang, Can and Chen, Dongdong and Liao, Jing},
  journal={arXiv preprint arXiv:2510.08527},
  year={2025}
}

@article{zheng2026versecrafter,
  title={VerseCrafter: Dynamic Realistic Video World Model with 4D Geometric Control},
  author={Zheng, Sixiao and Yin, Minghao and Hu, Wenbo and Li, Xiaoyu and Shan, Ying and Fu, Yanwei},
  journal={arXiv preprint arXiv:2601.05138},
  year={2026}
}

@article{sun2025worldplay,
  title={Worldplay: Towards long-term geometric consistency for real-time interactive world modeling},
  author={Sun, Wenqiang and Zhang, Haiyu and Wang, Haoyuan and Wu, Junta and Wang, Zehan and Wang, Zhenwei and Wang, Yunhong and Zhang, Jun and Wang, Tengfei and Guo, Chunchao},
  journal={arXiv preprint arXiv:2512.14614},
  year={2025}
}

@inproceedings{yu2025context,
  title={Context as memory: Scene-consistent interactive long video generation with memory retrieval},
  author={Yu, Jiwen and Bai, Jianhong and Qin, Yiran and Liu, Quande and Wang, Xintao and Wan, Pengfei and Zhang, Di and Liu, Xihui},
  booktitle={Proceedings of the SIGGRAPH Asia 2025 Conference Papers},
  pages={1--11},
  year={2025}
}

@article{huang2025voyager,
  title={Voyager: Long-range and world-consistent video diffusion for explorable 3d scene generation},
  author={Huang, Tianyu and Zheng, Wangguandong and Wang, Tengfei and Liu, Yuhao and Wang, Zhenwei and Wu, Junta and Jiang, Jie and Li, Hui and Lau, Rynson and Zuo, Wangmeng and others},
  journal={ACM Transactions on Graphics (TOG)},
  volume={44},
  number={6},
  pages={1--15},
  year={2025},
  publisher={ACM New York, NY, USA}
}

@inproceedings{ren2025gen3c,
  title={Gen3c: 3d-informed world-consistent video generation with precise camera control},
  author={Ren, Xuanchi and Shen, Tianchang and Huang, Jiahui and Ling, Huan and Lu, Yifan and Nimier-David, Merlin and M{\"u}ller, Thomas and Keller, Alexander and Fidler, Sanja and Gao, Jun},
  booktitle={Proceedings of the IEEE/CVF Conference on Computer Vision and Pattern Recognition},
  pages={6121--6132},
  year={2025}
}

@inproceedings{zhu2025aether,
  title={Aether: Geometric-aware unified world modeling},
  author={Zhu, Haoyi and Wang, Yifan and Zhou, Jianjun and Chang, Wenzheng and Zhou, Yang and Li, Zizun and Chen, Junyi and Shen, Chunhua and Pang, Jiangmiao and He, Tong},
  booktitle={Proceedings of the IEEE/CVF International Conference on Computer Vision},
  pages={8535--8546},
  year={2025}
}

@article{meng2025holocine,
  title={Holocine: Holistic generation of cinematic multi-shot long video narratives},
  author={Meng, Yihao and Ouyang, Hao and Yu, Yue and Wang, Qiuyu and Wang, Wen and Cheng, Ka Leong and Wang, Hanlin and Li, Yixuan and Chen, Cheng and Zeng, Yanhong and others},
  journal={arXiv preprint arXiv:2510.20822},
  year={2025}
}

@inproceedings{xiao2025videoauteur,
  title={Videoauteur: Towards long narrative video generation},
  author={Xiao, Junfei and Cheng, Feng and Qi, Lu and Gui, Liangke and Zhao, Yang and Lin, Shanchuan and Cen, Jiepeng and Ma, Zhibei and Yuille, Alan and Jiang, Lu},
  booktitle={Proceedings of the IEEE/CVF International Conference on Computer Vision},
  pages={19163--19173},
  year={2025}
}

@article{yang2025longlive,
  title={Longlive: Real-time interactive long video generation},
  author={Yang, Shuai and Huang, Wei and Chu, Ruihang and Xiao, Yicheng and Zhao, Yuyang and Wang, Xianbang and Li, Muyang and Xie, Enze and Chen, Yingcong and Lu, Yao and others},
  journal={arXiv preprint arXiv:2509.22622},
  year={2025}
}

@article{mao2025yume,
  title={Yume: An interactive world generation model},
  author={Mao, Xiaofeng and Lin, Shaoheng and Li, Zhen and Li, Chuanhao and Peng, Wenshuo and He, Tong and Pang, Jiangmiao and Chi, Mingmin and Qiao, Yu and Zhang, Kaipeng},
  journal={arXiv preprint arXiv:2507.17744},
  year={2025}
}

@article{lin2024ctrl,
  title={Ctrl-Adapter: An Efficient and Versatile Framework for Adapting Diverse Controls to Any Diffusion Model},
  author={Lin, Han and Cho, Jaemin and Zala, Abhay and Bansal, Mohit},
  journal={arXiv preprint arXiv:2404.09967},
  year={2024}
}

@inproceedings{radford2021learning,
  title={Learning transferable visual models from natural language supervision},
  author={Radford, Alec and Kim, Jong Wook and Hallacy, Chris and Ramesh, Aditya and Goh, Gabriel and Agarwal, Sandhini and Sastry, Girish and Askell, Amanda and Mishkin, Pamela and Clark, Jack and others},
  booktitle={International conference on machine learning},
  pages={8748--8763},
  year={2021},
  organization={PMLR}
}

@article{yang2024cogvideox,
  title={Cogvideox: Text-to-video diffusion models with an expert transformer},
  author={Yang, Zhuoyi and Teng, Jiayan and Zheng, Wendi and Ding, Ming and Huang, Shiyu and Xu, Jiazheng and Yang, Yuanming and Hong, Wenyi and Zhang, Xiaohan and Feng, Guanyu and others},
  journal={arXiv preprint arXiv:2408.06072},
  year={2024}
}

@inproceedings{xing2025dynamicrafter,
  title={Dynamicrafter: Animating open-domain images with video diffusion priors},
  author={Xing, Jinbo and Xia, Menghan and Zhang, Yong and Chen, Haoxin and Yu, Wangbo and Liu, Hanyuan and Liu, Gongye and Wang, Xintao and Shan, Ying and Wong, Tien-Tsin},
  booktitle={European Conference on Computer Vision},
  pages={399--417},
  year={2025},
  organization={Springer}
}

@article{wang2024boximator,
  title={Boximator: Generating rich and controllable motions for video synthesis},
  author={Wang, Jiawei and Zhang, Yuchen and Zou, Jiaxin and Zeng, Yan and Wei, Guoqiang and Yuan, Liping and Li, Hang},
  journal={arXiv preprint arXiv:2402.01566},
  year={2024}
}

@inproceedings{wu2025draganything,
  title={Draganything: Motion control for anything using entity representation},
  author={Wu, Weijia and Li, Zhuang and Gu, Yuchao and Zhao, Rui and He, Yefei and Zhang, David Junhao and Shou, Mike Zheng and Li, Yan and Gao, Tingting and Zhang, Di},
  booktitle={European Conference on Computer Vision},
  pages={331--348},
  year={2024},
  organization={Springer}
}

@article{he2024cameractrl,
  title={Cameractrl: Enabling camera control for text-to-video generation},
  author={He, Hao and Xu, Yinghao and Guo, Yuwei and Wetzstein, Gordon and Dai, Bo and Li, Hongsheng and Yang, Ceyuan},
  journal={arXiv preprint arXiv:2404.02101},
  year={2024}
}

@article{yang2024direct,
  title={Direct-a-video: Customized video generation with user-directed camera movement and object motion},
  author={Yang, Shiyuan and Hou, Liang and Huang, Haibin and Ma, Chongyang and Wan, Pengfei and Zhang, Di and Chen, Xiaodong and Liao, Jing},
  journal={arXiv preprint arXiv:2402.03162},
  year={2024}
}

@article{blattmann2023stable,
  title={Stable video diffusion: Scaling latent video diffusion models to large datasets},
  author={Blattmann, Andreas and Dockhorn, Tim and Kulal, Sumith and Mendelevitch, Daniel and Kilian, Maciej and Lorenz, Dominik and Levi, Yam and English, Zion and Voleti, Vikram and Letts, Adam and others},
  journal={arXiv preprint arXiv:2311.15127},
  year={2023}
}

@article{wan2025wan,
  title={Wan: Open and advanced large-scale video generative models},
  author={Wan, Team and Wang, Ang and Ai, Baole and Wen, Bin and Mao, Chaojie and Xie, Chen-Wei and Chen, Di and Yu, Feiwu and Zhao, Haiming and Yang, Jianxiao and others},
  journal={arXiv preprint arXiv:2503.20314},
  year={2025}
}

@inproceedings{ma2024trailblazer,
  title={Trailblazer: Trajectory control for diffusion-based video generation},
  author={Ma, Wan-Duo Kurt and Lewis, John P and Kleijn, W Bastiaan},
  booktitle={SIGGRAPH Asia 2024 Conference Papers},
  pages={1--11},
  year={2024}
}

@article{jiang2025vace,
  title={Vace: All-in-one video creation and editing},
  author={Jiang, Zeyinzi and Han, Zhen and Mao, Chaojie and Zhang, Jingfeng and Pan, Yulin and Liu, Yu},
  journal={arXiv preprint arXiv:2503.07598},
  year={2025}
}

@article{xing2024tooncrafter,
  title={Tooncrafter: Generative cartoon interpolation},
  author={Xing, Jinbo and Liu, Hanyuan and Xia, Menghan and Zhang, Yong and Wang, Xintao and Shan, Ying and Wong, Tien-Tsin},
  journal={ACM Transactions on Graphics (TOG)},
  volume={43},
  number={6},
  pages={1--11},
  year={2024},
  publisher={ACM New York, NY, USA}
}

@inproceedings{guo2024sparsectrl,
  title={Sparsectrl: Adding sparse controls to text-to-video diffusion models},
  author={Guo, Yuwei and Yang, Ceyuan and Rao, Anyi and Agrawala, Maneesh and Lin, Dahua and Dai, Bo},
  booktitle={European Conference on Computer Vision},
  pages={330--348},
  year={2024},
  organization={Springer}
}

@article{li2025magicmotion,
  title={Magicmotion: Controllable video generation with dense-to-sparse trajectory guidance},
  author={Li, Quanhao and Xing, Zhen and Wang, Rui and Zhang, Hui and Dai, Qi and Wu, Zuxuan},
  journal={arXiv preprint arXiv:2503.16421},
  year={2025}
}

@inproceedings{xing2025motioncanvas,
  title={Motioncanvas: Cinematic shot design with controllable image-to-video generation},
  author={Xing, Jinbo and Mai, Long and Ham, Cusuh and Huang, Jiahui and Mahapatra, Aniruddha and Fu, Chi-Wing and Wong, Tien-Tsin and Liu, Feng},
  booktitle={Proceedings of the Special Interest Group on Computer Graphics and Interactive Techniques Conference Conference Papers},
  pages={1--11},
  year={2025}
}

@inproceedings{wang2025cinemaster,
  title={Cinemaster: A 3d-aware and controllable framework for cinematic text-to-video generation},
  author={Wang, Qinghe and Luo, Yawen and Shi, Xiaoyu and Jia, Xu and Lu, Huchuan and Xue, Tianfan and Wang, Xintao and Wan, Pengfei and Zhang, Di and Gai, Kun},
  booktitle={Proceedings of the Special Interest Group on Computer Graphics and Interactive Techniques Conference Conference Papers},
  pages={1--10},
  year={2025}
}

@inproceedings{zhang2025tora,
  title={Tora: Trajectory-oriented diffusion transformer for video generation},
  author={Zhang, Zhenghao and Liao, Junchao and Li, Menghao and Dai, Zuozhuo and Qiu, Bingxue and Zhu, Siyu and Qin, Long and Wang, Weizhi},
  booktitle={Proceedings of the Computer Vision and Pattern Recognition Conference},
  pages={2063--2073},
  year={2025}
}

@inproceedings{burgert2025go,
  title={Go-with-the-flow: Motion-controllable video diffusion models using real-time warped noise},
  author={Burgert, Ryan and Xu, Yuancheng and Xian, Wenqi and Pilarski, Oliver and Clausen, Pascal and He, Mingming and Ma, Li and Deng, Yitong and Li, Lingxiao and Mousavi, Mohsen and others},
  booktitle={Proceedings of the Computer Vision and Pattern Recognition Conference},
  pages={13--23},
  year={2025}
}

@inproceedings{gu2025diffusion,
  title={Diffusion as shader: 3d-aware video diffusion for versatile video generation control},
  author={Gu, Zekai and Yan, Rui and Lu, Jiahao and Li, Peng and Dou, Zhiyang and Si, Chenyang and Dong, Zhen and Liu, Qifeng and Lin, Cheng and Liu, Ziwei and others},
  booktitle={Proceedings of the Special Interest Group on Computer Graphics and Interactive Techniques Conference Conference Papers},
  pages={1--12},
  year={2025}
}

@inproceedings{geng2025motion,
  title={Motion prompting: Controlling video generation with motion trajectories},
  author={Geng, Daniel and Herrmann, Charles and Hur, Junhwa and Cole, Forrester and Zhang, Serena and Pfaff, Tobias and Lopez-Guevara, Tatiana and Aytar, Yusuf and Rubinstein, Michael and Sun, Chen and others},
  booktitle={Proceedings of the Computer Vision and Pattern Recognition Conference},
  pages={1--12},
  year={2025}
}

@article{guo2023animatediff,
  title={Animatediff: Animate your personalized text-to-image diffusion models without specific tuning},
  author={Guo, Yuwei and Yang, Ceyuan and Rao, Anyi and Liang, Zhengyang and Wang, Yaohui and Qiao, Yu and Agrawala, Maneesh and Lin, Dahua and Dai, Bo},
  journal={arXiv preprint arXiv:2307.04725},
  year={2023}
}

@misc{chen2024videocrafter2,
      title={VideoCrafter2: Overcoming Data Limitations for High-Quality Video Diffusion Models}, 
      author={Haoxin Chen and Yong Zhang and Xiaodong Cun and Menghan Xia and Xintao Wang and Chao Weng and Ying Shan},
      year={2024},
      eprint={2401.09047},
      archivePrefix={arXiv},
      primaryClass={cs.CV}
}

@article{ravi2024sam,
  title={Sam 2: Segment anything in images and videos},
  author={Ravi, Nikhila and Gabeur, Valentin and Hu, Yuan-Ting and Hu, Ronghang and Ryali, Chaitanya and Ma, Tengyu and Khedr, Haitham and R{\"a}dle, Roman and Rolland, Chloe and Gustafson, Laura and others},
  journal={arXiv preprint arXiv:2408.00714},
  year={2024}
}

@inproceedings{xiao2024spatialtracker,
  title={Spatialtracker: Tracking any 2d pixels in 3d space},
  author={Xiao, Yuxi and Wang, Qianqian and Zhang, Shangzhan and Xue, Nan and Peng, Sida and Shen, Yujun and Zhou, Xiaowei},
  booktitle={Proceedings of the IEEE/CVF Conference on Computer Vision and Pattern Recognition},
  pages={20406--20417},
  year={2024}
}

@inproceedings{bian2025videopainter,
  title={Videopainter: Any-length video inpainting and editing with plug-and-play context control},
  author={Bian, Yuxuan and Zhang, Zhaoyang and Ju, Xuan and Cao, Mingdeng and Xie, Liangbin and Shan, Ying and Xu, Qiang},
  booktitle={Proceedings of the Special Interest Group on Computer Graphics and Interactive Techniques Conference Conference Papers},
  pages={1--12},
  year={2025}
}

@article{pont20172017,
  title={The 2017 davis challenge on video object segmentation},
  author={Pont-Tuset, Jordi and Perazzi, Federico and Caelles, Sergi and Arbel{\'a}ez, Pablo and Sorkine-Hornung, Alex and Van Gool, Luc},
  journal={arXiv preprint arXiv:1704.00675},
  year={2017}
}

@article{unterthiner2018towards,
  title={Towards accurate generative models of video: A new metric \& challenges},
  author={Unterthiner, Thomas and Van Steenkiste, Sjoerd and Kurach, Karol and Marinier, Raphael and Michalski, Marcin and Gelly, Sylvain},
  journal={arXiv preprint arXiv:1812.01717},
  year={2018}
}

@article{bian2025gs,
  title={Gs-dit: Advancing video generation with pseudo 4d gaussian fields through efficient dense 3d point tracking},
  author={Bian, Weikang and Huang, Zhaoyang and Shi, Xiaoyu and Li, Yijin and Wang, Fu-Yun and Li, Hongsheng},
  journal={arXiv preprint arXiv:2501.02690},
  year={2025}
}

@article{wang2026matrix,
  title={Matrix-game 3.0: Real-time and streaming interactive world model with long-horizon memory},
  author={Wang, Zile and Liu, Zexiang and Li, Jiaxing and Huang, Kaichen and Xu, Baixin and Kang, Fei and An, Mengyin and Wang, Peiyu and Jiang, Biao and Wei, Yichen and others},
  journal={arXiv preprint arXiv:2604.08995},
  year={2026}
}

@inproceedings{bhat2024loosecontrol,
  title={Loosecontrol: Lifting controlnet for generalized depth conditioning},
  author={Bhat, Shariq Farooq and Mitra, Niloy and Wonka, Peter},
  booktitle={ACM SIGGRAPH 2024 Conference Papers},
  pages={1--11},
  year={2024}
}

@article{liu2026worldweaver,
  title={Worldweaver: Generating long-horizon video worlds via rich perception},
  author={Liu, Zhiheng and Deng, Xueqing and Chen, Shoufa and Wang, Angtian and Guo, Qiushan and Han, Mingfei and Xue, Zeyue and Chen, Mengzhao and Luo, Ping and Yang, Linjie},
  journal={Advances in Neural Information Processing Systems},
  volume={38},
  pages={46268--46293},
  year={2026}
}

@inproceedings{zhang2025i2v3d,
  title={I2V3D: Controllable image-to-video generation with 3D guidance},
  author={Zhang, Zhiyuan and Chen, Dongdong and Liao, Jing},
  booktitle={Proceedings of the IEEE/CVF International Conference on Computer Vision},
  pages={13360--13371},
  year={2025}
}

@inproceedings{liu2025shape,
  title={Shape-for-motion: Precise and consistent video editing with 3d proxy},
  author={Liu, Yuhao and Wang, Tengfei and Liu, Fang and Wang, Zhenwei and Lau, Rynson WH},
  booktitle={Proceedings of the SIGGRAPH Asia 2025 Conference Papers},
  pages={1--12},
  year={2025}
}

@article{wang2026latent,
  title={Latent Spatial Memory for Video World Models},
  author={Wang, Weijie and Zhao, Haoyu and Yang, Yifan and Chen, Feng and Zhang, Zeyu and He, Yefei and Duan, Zicheng and Chen, Donny Y and Yang, Yuqing and Zhuang, Bohan},
  journal={arXiv preprint arXiv:2606.09828},
  year={2026}
}

@article{yu2026mosaicmem,
  title={Mosaicmem: Hybrid spatial memory for controllable video world models},
  author={Yu, Wei and Qian, Runjia and Li, Yumeng and Wang, Liquan and Yin, Songheng and Anthony, Dennis and Ye, Yang and Li, Yidi and Wan, Weiwei and Garg, Animesh and others},
  journal={arXiv preprint arXiv:2603.17117},
  year={2026}
}

@article{yi2025deep,
  title={Deep forcing: Training-free long video generation with deep sink and participative compression},
  author={Yi, Jung and Jang, Wooseok and Cho, Paul Hyunbin and Nam, Jisu and Yoon, Heeji and Kim, Seungryong},
  journal={arXiv preprint arXiv:2512.05081},
  year={2025}
}

@inproceedings{zhang2018unreasonable,
  title={The unreasonable effectiveness of deep features as a perceptual metric},
  author={Zhang, Richard and Isola, Phillip and Efros, Alexei A and Shechtman, Eli and Wang, Oliver},
  booktitle={Proceedings of the IEEE conference on computer vision and pattern recognition},
  pages={586--595},
  year={2018}
}

@inproceedings{eigen2014depth,
  title={Depth Map Prediction from a Single Image using a Multi-Scale Deep Network},
  author={Eigen, David and Puhrsch, Christian and Fergus, Rob},
  booktitle={Advances in Neural Information Processing Systems},
  year={2014}
}

@article{yi2026worldkv,
title={WorldKV: Efficient World Memory with World Retrieval and Compression},
author={Yi, Jung and Kim, Minjae and Cho, Paul Hyunbin and Jang, Wooseok and Yun, Sangdoo and Kim, Seungryong},
journal={arXiv preprint arXiv:2605.22718},
year={2026}
}

@article{yu2026memlearner,
  title={MemLearner: Learning to Query Context memory for Video World Models},
  author={Yu, Jiwen and Gao, Jianxiong and Bai, Jianhong and Qin, Yiran and Huang, Kaiyi and Liu, Quande and Wang, Xintao and Wan, Pengfei and Gai, Kun and Liu, Xihui},
  journal={arXiv preprint arXiv:2606.31734},
  year={2026}
}

@article{li2025sekai,
    title={Sekai: A Video Dataset towards World Exploration}, 
    author={Zhen Li and Chuanhao Li and Xiaofeng Mao and Shaoheng Lin and Ming Li and Shitian Zhao and Zhaopan Xu and Xinyue Li and Yukang Feng and Jianwen Sun and Zizhen Li and Fanrui Zhang and Jiaxin Ai and Zhixiang Wang and Yuwei Wu and Tong He and Jiangmiao Pang and Yu Qiao and Yunde Jia and Kaipeng Zhang},
    journal={arXiv preprint arXiv:2506.15675},
    year={2025}
}

@article{wang2025spatialvid,
  title={Spatialvid: A large-scale video dataset with spatial annotations},
  author={Wang, Jiahao and Yuan, Yufeng and Zheng, Rujie and Lin, Youtian and Gao, Jian and Chen, Lin-Zhuo and Bao, Yajie and Zhang, Yi and Zeng, Chang and Zhou, Yanxi and others},
  journal={arXiv preprint arXiv:2509.09676},
  year={2025}
}

@article{lin2025depth,
  title={Depth anything 3: Recovering the visual space from any views},
  author={Lin, Haotong and Chen, Sili and Liew, Junhao and Chen, Donny Y and Li, Zhenyu and Shi, Guang and Feng, Jiashi and Kang, Bingyi},
  journal={arXiv preprint arXiv:2511.10647},
  year={2025}
}

@inproceedings{li2026storyblender,
  title={Storyblender: Inter-shot consistent and editable 3d storyboard with spatial-temporal dynamics},
  author={Li, Bingliang and Sun, Zhenhong and Bian, Jiaming and Wu, Yuehao and Wang, Yifu and Li, Hongdong and Bian, Yatao and Mo, Huadong and Dong, Daoyi},
  booktitle={European Conference on Computer Vision},
  pages={130--147},
  year={2026},
  organization={Springer}
}

@article{zhang2026connected,
  title={Connected self forcing: Beyond local learning in video autoregression},
  author={Zhang, Dongbin and Zheng, Chaoda and Chen, Kangjie and Li, Xiangyu and Chen, Shijia and Deng, Jinhao and Zhang, Yuqi and Jiang, Guangfeng and Lin, Hongbin and Wai, Choo Sin and others},
  journal={arXiv preprint arXiv:2610.12156},
  year={2026}
}

@article{zhuang2026self,
  title={Self Gradient Forcing: Native Long Video Extrapolation},
  author={Zhuang, Junhao and Zhang, Shiyi and Bian, Yuxuan and Li, Yaowei and Luo, Yawen and Liu, Yijun and Jin, Weiyang and Zhang, Songchun and He, Xianglong and Zhang, Xuying and others},
  journal={arXiv preprint arXiv:2607.20368},
  year={2026}
}

@article{zhou2018stereo,
  title={Stereo magnification: Learning view synthesis using multiplane images},
  author={Zhou, Tinghui and Tucker, Richard and Flynn, John and Fyffe, Graham and Snavely, Noah},
  journal={arXiv preprint arXiv:1805.09817},
  year={2018}
}

@inproceedings{lan2026stream3r,
  title={Stream3r: Scalable sequential 3d reconstruction with causal transformer},
  author={Lan, Yushi and Luo, Yihang and Hong, Fangzhou and Zhou, Shangchen and Chen, Honghua and Lyu, Zhaoyang and Dai, Bo and Yang, Shuai and Loy, Chen Change and Pan, Xingang},
  booktitle={International Conference on Learning Representations},
  volume={2026},
  pages={42746--42768},
  year={2026}
}

@inproceedings{wang2025vggt,
  title={VGGT: Visual Geometry Grounded Transformer},
  author={Wang, Jianyuan and Chen, Minghao and Karaev, Nikita and Vedaldi, Andrea and Rupprecht, Christian and Novotny, David},
  booktitle={Proceedings of the IEEE/CVF Conference on Computer Vision and Pattern Recognition},
  pages={5294--5306},
  year={2025}
}

@article{karaev2024cotracker3,
  title={CoTracker3: Simpler and Better Point Tracking by Pseudo-Labelling Real Videos},
  author={Karaev, Nikita and Makarov, Iurii and Wang, Jianyuan and Neverova, Natalia and Vedaldi, Andrea and Rupprecht, Christian},
  journal={arXiv preprint arXiv:2410.11831},
  year={2024}
}
\bibliographystyle{iclr2026_conference}

\clearpage
\appendix
\section{Appendix}

This supplement details model settings, baseline adaptation, and evaluation protocols, and presents additional experiments and applications.

% =========================================================
\subsection{Model Variants}
\label{sec:supp_training}

We train bidirectional Wan2.2~\citep{wan2025wan} models at 5B and 14B
scales. The 14B model is included to enable comparison with baselines using
similarly sized backbones. We distill the 5B model into a causal
streaming generator following the procedure described in the main paper.
All streaming results use the distilled 5B model, while all ablation studies
use the bidirectional 5B model. We report the bidirectional 5B
variant in the main comparison to separate the effects of architecture and
model scale.

\paragraph{\textcolor{black}{Streaming inference settings.}}
\textcolor{black}{The distilled 5B streaming model achieves approximately 18.6 FPS on four H20 GPUs using sequence parallelism. We partition video tokens across GPUs to distribute denoising computation, with cross-GPU communication preserving attention across partitions. We use MG-LightVAE v2 from Matrix-Game 3.0~\citep{wang2026matrix} for latent-to-video decoding.}

% =========================================================

% =========================================================
\subsection{Baseline Adaptation}
\label{sec:supp_baselines}

We compare against two groups of methods: geometry-aware control methods and
long-video generation methods. FlexTraj~\citep{zhang2025flextraj}, Spmem~\citep{wu2026video}, and Matrix-Game3~\citep{wang2026matrix} use 5B-scale backbones, while VerseCrafter~\citep{zheng2026versecrafter}
and LiveWorld~\citep{duan2026liveworld} use 14B-scale backbones.

\paragraph{Geometry-aware control methods.}
We compare with FlexTraj~\citep{zhang2025flextraj} and
VerseCrafter~\citep{zheng2026versecrafter}. These methods are originally
designed for I2V generation and do not explicitly maintain
long-term memory. To extend them to long-video generation, we generate videos
chunk by chunk and use the last frame of each chunk as the input
image for the next chunk.

\paragraph{Long-video generation methods.}
We compare with Matrix-Game3~\citep{wang2026matrix},
Spmem~\citep{wu2026video}, and LiveWorld~\citep{duan2026liveworld}.

Matrix-Game3 uses keyboard actions rather than camera trajectories.
We convert our camera poses into keyboard-style signals
following Yume~\citep{mao2025yume}.

Spmem and LiveWorld rely on point-cloud-based spatial representations.
To provide comparable geometric information, we convert our voxel fields into
dense point clouds using multi-frame ray casting from the voxel geometry and
use the resulting point clouds as their spatial inputs.

% =========================================================

\subsection{VM-4D Revisit Benchmark}
\label{sec:supp_vm4d}

We construct VM-4D to evaluate long-range consistency under camera revisits
and dynamic scene evolution. The benchmark contains 360 scenes, each with
401 frames. Each scene provides a high-quality rerendered input image, a
camera trajectory, and corresponding static and dynamic voxel controls. We design 16 camera trajectories with different
moving-out-and-return patterns to cover diverse revisit behaviors. We consider two revisit settings.

\paragraph{Same-pose revisit.}
This setting contains 177 scenes. The camera follows an
$A \rightarrow B \rightarrow A \rightarrow B \rightarrow A$
trajectory, repeatedly leaving and revisiting previously observed regions.
It primarily evaluates whether a model can recover scene appearance and
geometry after content moves out of view and later reappears.

\paragraph{Different-pose revisit.}
This setting contains 183 scenes. Instead of returning to the same
camera pose, the camera revisits the same scene or object region from different
viewpoints. This setting evaluates consistency under viewpoint
changes.

\subsection{VM-4D Evaluation Metrics}
\label{sec:supp_metrics}

Because ground-truth future videos are generally unavailable for
out-of-sight dynamic content, we follow a reference-based evaluation
protocol~\citep{duan2026liveworld}.

\paragraph{Revisit consistency.}
For same-pose revisits, we evaluate static scene regions using PSNR, SSIM,
and LPIPS~\citep{zhang2018unreasonable} at two revisit positions,
denoted as RetA and RetB.

RetA compares the first and final observations of region $A$, corresponding
to content visible in the initial view. RetB compares the first and second
observations of region $B$, corresponding to a region first revealed after
the camera moves away from the initial view. These measurements evaluate
whether previously observed content can be recovered consistently after
leaving the field of view.

\paragraph{\textcolor{black}{Dynamic foreground appearance consistency.}}
\textcolor{black}{CLIP-I$_0$ compares each frame's foreground with the first-frame foreground to measure appearance consistency. }

\paragraph{Geometric control.}
We evaluate geometric consistency using depth RMSE (D-RMSE)
following~\citep{eigen2014depth}. Lower D-RMSE indicates better agreement
between the generated geometry and the target geometric control. The depth is estimated by Depth-anything-3~\citep{lin2025depth}.

\paragraph{Video consistency.}
We compute CLIP image similarity
(CLIP-I~\citep{radford2021learning}) between consecutive frames, separately
for foreground and background regions. This evaluates temporal appearance
consistency for dynamic objects and static scene content.

% =========================================================
\subsection{VBench-I2V Evaluation}
\label{sec:supp_vbench}

In addition to VM-4D, we evaluate general image-to-video generation quality
on 450 videos from SpatialViD~\citep{wang2025spatialvid}, filtered following
VerseCrafter~\citep{zheng2026versecrafter}. We use the VBench-I2V evaluation
protocol and report eight dimensions covering visual quality, motion, temporal
consistency, and image-conditioned consistency. The overall score reported in
the main paper is the arithmetic mean of these eight dimensions.

\subsection{More Results and Applications}
\label{sec:supp_more_results}

\begin{figure*}[t]
    \centering
    \includegraphics[width=1.0\textwidth]{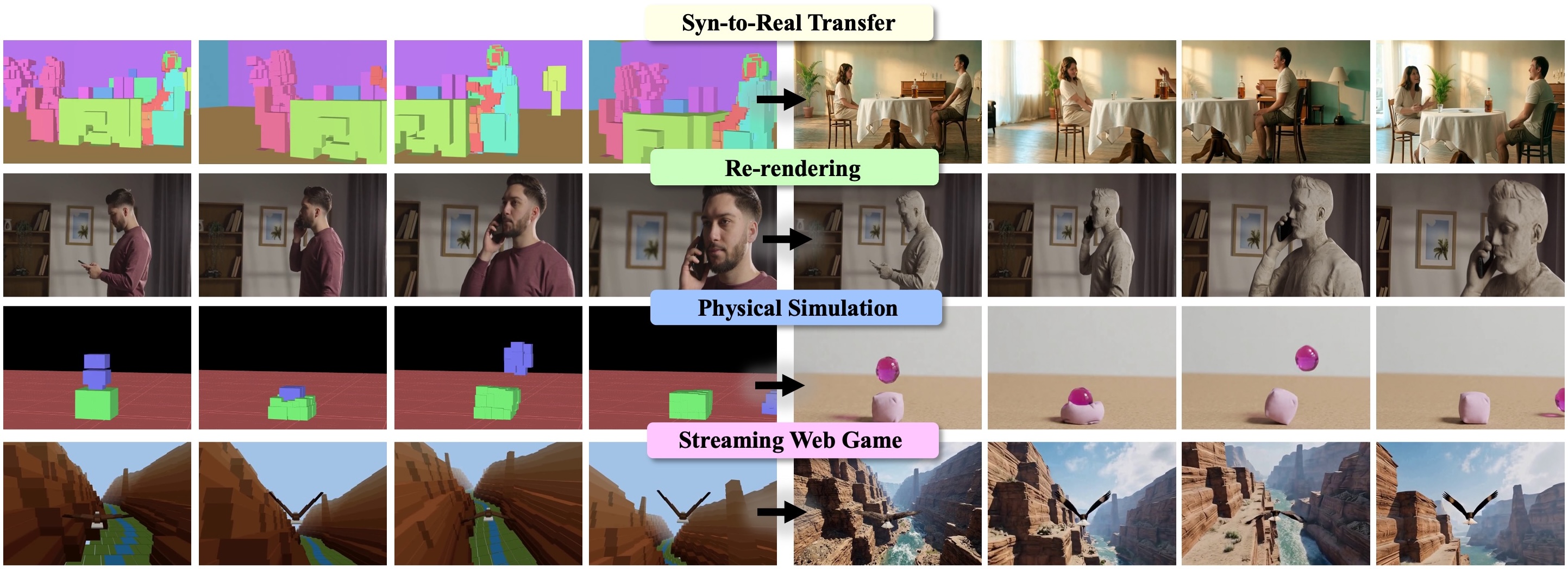}
  \caption{
  More examples, showing consistent video synthesis across voxel-controlled scenarios.
}
    \label{fig:more_results}
\end{figure*}

We provide \textbf{additional results on a static project webpage} illustrating diverse applications.

\paragraph{Filmmaking applications.}
For syn-to-real transfer, we collect Blender scenes and animate foreground characters with Mixamo motions to obtain controllable voxel trajectories and camera paths, including scenes constructed with StoryBlender~\citep{li2026storyblender}. For re-rendering, we estimate voxel trajectories directly from source videos. For both settings, the initial frame is first re-rendered with Nano Banana 2, and VoxelMem then generates the video with the corresponding voxel controls.

\paragraph{Physical simulation.}
For physics-driven generation, we construct synthetic scenes using Pybullet~\citep{panerati2021learning} engine, which provides rigid-body physics simulation for dynamic multi-object scenes. 
We obtain object trajectories (rotation/translation) from the simulator and convert the resulting time-varying geometry into voxel controls. 
VoxelMem then generates realistic videos conditioned on these simulated dynamics, enabling physically plausible video generation.

\paragraph{Streaming web-game generation.}
For the streaming application, we use Gemini 3.0 Pro to generate Three.js code for constructing voxel-style web games, including the 3D scene, game logic, and interactive controls. User interactions determine the future scene and camera evolution, which are converted into voxel controls and passed to the VoxelMem for streaming generation.

\subsection{\textcolor{black}{Long-Horizon Scalability}}\label{sec:long_horizon}
\begin{figure}[t]\centering
\includegraphics[width=\linewidth]{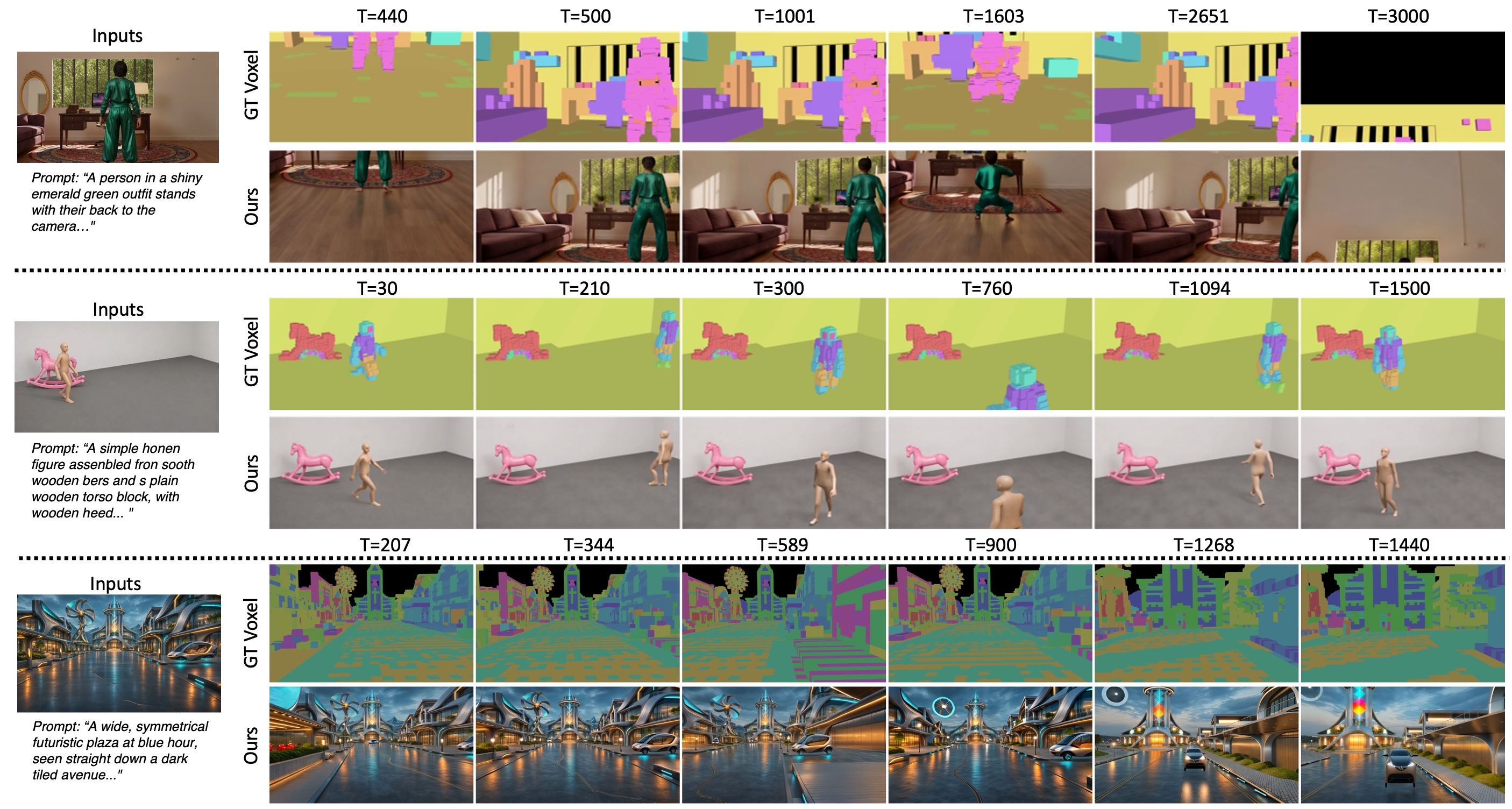}
\caption{\textcolor{black}{Minute-scale long-horizon generation at 16 FPS. The first two examples maintain scene layout and object appearance under limited camera translation, with the longest rollout reaching 3,000 frames (187.5 seconds). In the third example, large camera translations lead to frames from later stages of generation being selected as memory references; appearance errors enter local memory and accumulate through updates and reuse, with the fan beginning to drift around frame 900.}}
\label{fig:long_horizon}
\end{figure}

\textcolor{black}{Figure~\ref{fig:long_horizon} presents minute-scale rollouts, with the longest sequence reaching 3,000 frames (187.5 seconds at 16 FPS). When camera translation within the scene is limited (the first two examples), scene layout and object appearance remain consistent while the specified motion continues, supported by our memory and the input first-frame anchor. However, large camera translations lead to frames from later stages of generation being selected as memory references. Appearance errors in these frames can enter local memory and accumulate through repeated updates and reuse, eventually causing drift. In the third example, the fan begins to drift around frame 900 as the camera moves closer. Sustaining generation through prolonged scene changes remains challenging. Our method may benefit from concurrent advances such as Self-Gradient-Forcing~\citep{zhuang2026self} and Connected-Self-Forcing~\citep{zhang2026connected} to improve long-horizon stability.}

\subsection{\textcolor{black}{Noisy Voxel Inputs}}\label{sec:noisy_voxel}
\begin{figure}[t]\centering
\includegraphics[width=\linewidth]{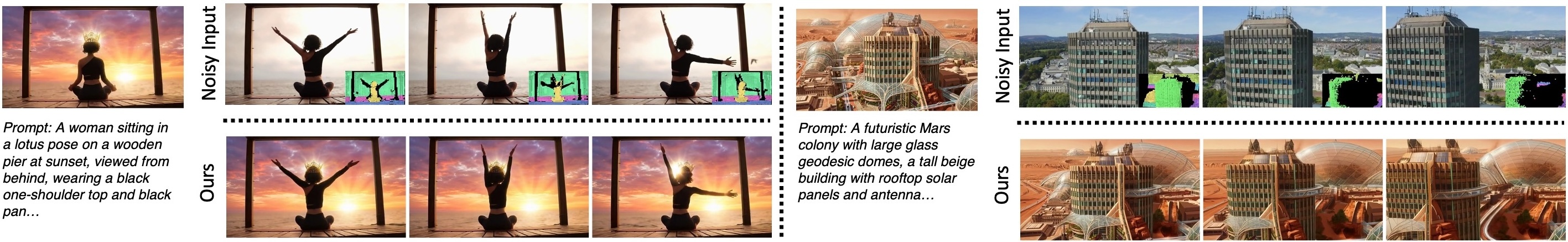}
\caption{\textcolor{black}{Robustness to noisy tracking-derived voxel inputs. The voxel inputs exhibit holes and unstable geometry, while the generated videos retain coherent subject appearance and scene structure in the human-motion and building examples.}}
\label{fig:noisy_voxel}
\end{figure}

\textcolor{black}{Our model is trained with approximately 40K real-world videos paired with estimated voxels (Sec.~5.1), exposing it to reconstruction and tracking noise. Figure~\ref{fig:noisy_voxel} illustrates tracking-derived controls with holes from missing observations and frame-to-frame jitter in the estimated geometry. Despite these imperfect controls, the generated woman follows the arm motion while retaining her appearance and the sunset setting; the building example preserves coherent architectural structure as the view changes. The model synthesizes continuous image content instead of reproducing the holes and irregularities in the voxel inputs.}

\subsection{\textcolor{black}{Additional Public Benchmarks}}\label{sec:more_benchmarks}
\textcolor{black}{We evaluate on DAVIS videos~\citep{pont20172017} and 450 sampled RealEstate10K videos~\citep{zhou2018stereo} using PSNR, SSIM, LPIPS, DINO-I, FVD, and CLIP-I, alongside trajectory, rotation, and translation errors (Table~\ref{tab:public_benchmarks}). VoxelMem achieves the best PSNR, SSIM, LPIPS, DINO-I, and FVD on both datasets. Compared with the strongest baseline for each metric, it improves PSNR by 0.49/0.78 dB and reduces LPIPS by 16.7\%/13.7\% on DAVIS/RealEstate10K, respectively, indicating stronger consistency with the reference videos and higher visual quality. Our method also achieves the lowest trajectory, rotation, and translation errors on both datasets, demonstrating better motion alignment, while maintaining competitive CLIP-I.}

\paragraph{\textcolor{black}{Evaluation metrics.}}
\textcolor{black}{PSNR, SSIM, and LPIPS~\citep{zhang2018unreasonable} measure reconstruction and perceptual agreement with ground-truth frames. DINO-I measures similarity between predicted and ground-truth frames in DINO feature space. We report FVD~\citep{unterthiner2018towards} for video-distribution quality. CLIP-I~\citep{radford2021learning} measures consistency between consecutive generated frames.}

\paragraph{\textcolor{black}{Control-error protocol.}}
\textcolor{black}{We adopt the metric concepts of FlexTraj~\citep{zhang2025flextraj} and CameraCtrl/VerseCrafter~\citep{he2024cameractrl,zheng2026versecrafter}, with the following implementation. We compare the first $\min(L,81)$ valid frames at $832\times480$ and average scores equally over videos. \textbf{TrajErr} is the mean 2D Euclidean distance in pixels between CoTracker3~\citep{karaev2024cotracker3} trajectories initialized at the same 336 first-frame grid points, using source-visible observations and excluding the query frame. For camera errors, VGGT~\citep{wang2025vggt} estimates generated-video poses; references are source-video VGGT poses for DAVIS and official poses for RealEstate10K. Both camera-to-world trajectories are expressed relative to their own first frames. \textbf{RotErr} is the mean SO(3) geodesic angle in degrees. \textbf{TransErr} is the mean Euclidean camera-center distance after normalizing the reference trajectory by its maximum displacement and fitting one nonnegative scale to the predicted trajectory over all frames.}

\begin{table}[t]\centering
\caption{\textcolor{black}{Results on DAVIS~\citep{pont20172017} and RealEstate10K~\citep{zhou2018stereo} (450 sampled videos). DINO-I compares predictions with ground truth. TrajErr is in pixels, RotErr in degrees, and TransErr is normalized. Bold indicates the best result within each dataset.}}
\label{tab:public_benchmarks}
\setlength{\tabcolsep}{3pt}
\resizebox{\linewidth}{!}{\begin{tabular}{lrrrrrr|rrr}\toprule
\textcolor{black}{Method} & \textcolor{black}{PSNR $\uparrow$} & \textcolor{black}{SSIM $\uparrow$} & \textcolor{black}{LPIPS $\downarrow$} & \textcolor{black}{DINO-I $\uparrow$} & \textcolor{black}{FVD $\downarrow$} & \textcolor{black}{CLIP-I $\uparrow$} & \textcolor{black}{TrajErr $\downarrow$} & \textcolor{black}{RotErr $\downarrow$} & \textcolor{black}{TransErr $\downarrow$} \\
\midrule\multicolumn{10}{c}{\textcolor{black}{\textbf{DAVIS}}} \\
\midrule
\textcolor{black}{FlexTraj~\citep{zhang2025flextraj}} & \textcolor{black}{14.70} & \textcolor{black}{0.4400} & \textcolor{black}{0.4743} & \textcolor{black}{0.7728} & \textcolor{black}{635.02} & \textcolor{black}{0.9695} & \textcolor{black}{32.83} & \textcolor{black}{5.81} & \textcolor{black}{0.311} \\
\textcolor{black}{VerseCrafter~\citep{zheng2026versecrafter}} & \textcolor{black}{13.81} & \textcolor{black}{0.4166} & \textcolor{black}{0.4815} & \textcolor{black}{0.7570} & \textcolor{black}{930.23} & \textcolor{black}{0.9778} & \textcolor{black}{57.02} & \textcolor{black}{9.41} & \textcolor{black}{0.361} \\
\textcolor{black}{LiveWorld~\citep{duan2026liveworld}} & \textcolor{black}{12.74} & \textcolor{black}{0.3714} & \textcolor{black}{0.5192} & \textcolor{black}{0.7207} & \textcolor{black}{999.28} & \textcolor{black}{\textbf{0.9824}} & \textcolor{black}{62.15} & \textcolor{black}{10.05} & \textcolor{black}{0.345} \\
\textcolor{black}{Ours} & \textcolor{black}{\textbf{15.19}} & \textcolor{black}{\textbf{0.4812}} & \textcolor{black}{\textbf{0.3951}} & \textcolor{black}{\textbf{0.7996}} & \textcolor{black}{\textbf{578.46}} & \textcolor{black}{0.9714} & \textcolor{black}{\textbf{15.26}} & \textcolor{black}{\textbf{4.82}} & \textcolor{black}{\textbf{0.277}} \\
\midrule\multicolumn{10}{c}{\textcolor{black}{\textbf{RealEstate10K (450 sampled videos)}}} \\
\midrule
\textcolor{black}{FlexTraj~\citep{zhang2025flextraj}} & \textcolor{black}{17.41} & \textcolor{black}{0.5855} & \textcolor{black}{0.3027} & \textcolor{black}{0.9333} & \textcolor{black}{59.91} & \textcolor{black}{\textbf{0.9941}} & \textcolor{black}{12.25} & \textcolor{black}{1.36} & \textcolor{black}{0.106} \\
\textcolor{black}{VerseCrafter~\citep{zheng2026versecrafter}} & \textcolor{black}{18.29} & \textcolor{black}{0.6261} & \textcolor{black}{0.2446} & \textcolor{black}{0.9454} & \textcolor{black}{60.67} & \textcolor{black}{0.9916} & \textcolor{black}{9.35} & \textcolor{black}{1.51} & \textcolor{black}{0.119} \\
\textcolor{black}{LiveWorld~\citep{duan2026liveworld}} & \textcolor{black}{15.60} & \textcolor{black}{0.5558} & \textcolor{black}{0.3462} & \textcolor{black}{0.9044} & \textcolor{black}{114.11} & \textcolor{black}{0.9927} & \textcolor{black}{10.91} & \textcolor{black}{1.77} & \textcolor{black}{0.140} \\
\textcolor{black}{Ours} & \textcolor{black}{\textbf{19.07}} & \textcolor{black}{\textbf{0.6649}} & \textcolor{black}{\textbf{0.2110}} & \textcolor{black}{\textbf{0.9476}} & \textcolor{black}{\textbf{54.86}} & \textcolor{black}{0.9936} & \textcolor{black}{\textbf{4.26}} & \textcolor{black}{\textbf{0.98}} & \textcolor{black}{\textbf{0.085}} \\
\bottomrule\end{tabular}}\end{table}

\subsection{\textcolor{black}{Fair Geometric-Input Comparison}}\label{sec:fair_comparison}
\begin{figure}[t]\centering
\includegraphics[width=\linewidth]{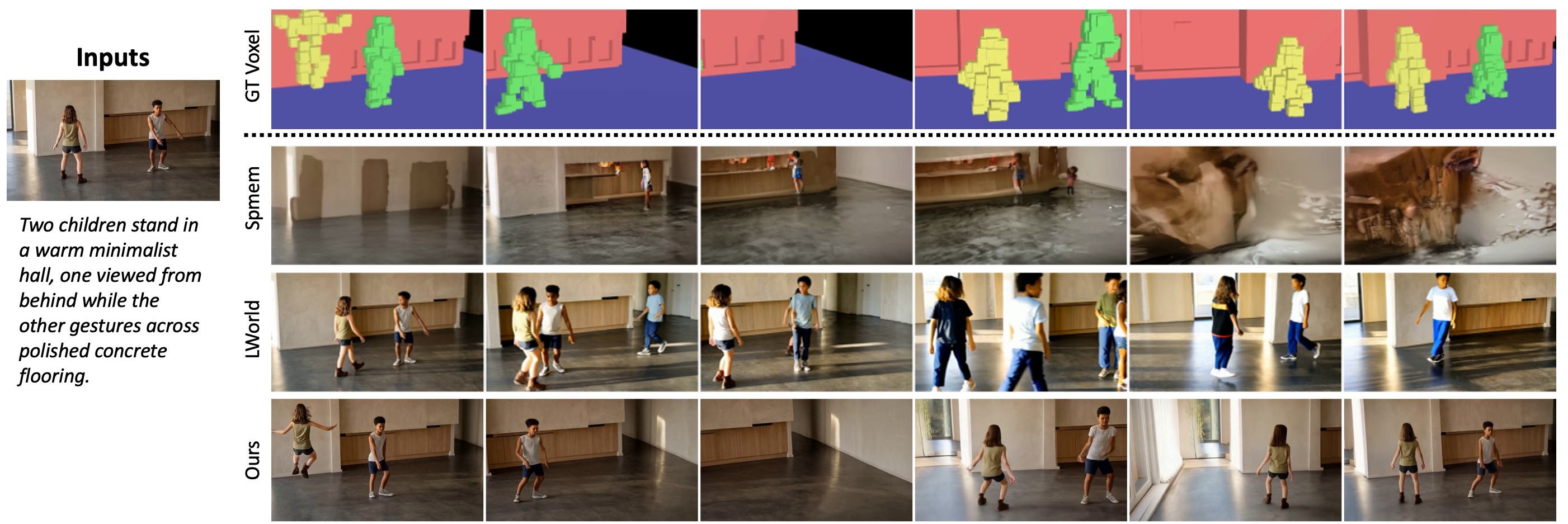}
\caption{\textcolor{black}{Qualitative comparison with externally estimated point clouds and camera parameters: LiveWorld~\citep{duan2026liveworld} uses STream3R~\citep{lan2026stream3r} and Spmem~\citep{wu2026video} uses Depth Anything 3~\citep{lin2025depth}. The GT Voxel row shows the voxel control for VoxelMem.}}
\label{fig:fair_baseline_comparison}
\end{figure}

\textcolor{black}{We align the geometric inputs across methods by deriving their controls from the same ground-truth 3D structure and adapting them to each method's input interface, providing more accurate geometry than inputs estimated by external models. Figure~\ref{fig:fair_baseline_comparison} additionally compares baselines using point clouds and camera parameters estimated from video: LiveWorld~\citep{duan2026liveworld} uses STream3R~\citep{lan2026stream3r} to obtain its point-cloud and camera inputs, while Spmem~\citep{wu2026video} obtains these inputs using Depth Anything 3~\citep{lin2025depth}. The GT Voxel row shows the voxel control used by VoxelMem.}

\subsection{\textcolor{black}{Dynamic Appearance and Memory Refresh}}\label{sec:appearance_refresh}
\begin{figure}[!htbp]\centering
\includegraphics[width=\linewidth]{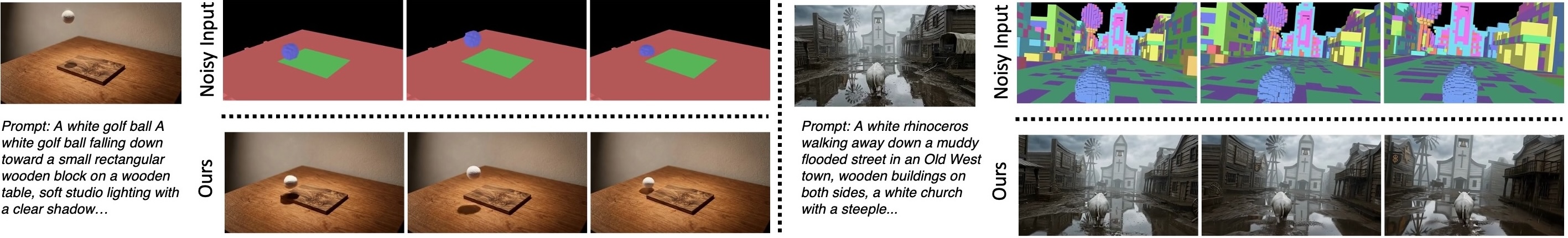}
\caption{\textcolor{black}{Dynamic appearance under refreshable voxel-memory guidance. Left: the golf ball's cast shadow changes with its position above the wooden surface. Right: reflections on the flooded street evolve as the rhinoceros moves. The diffusion model synthesizes these appearance effects beyond the coarse voxel controls.}}
\label{fig:voxel_appearance}
\end{figure}

\textcolor{black}{The diffusion model synthesizes the final appearance rather than copying cached patches directly, allowing it to adjust lighting-dependent effects beyond the coarse geometric controls. In Fig.~\ref{fig:voxel_appearance}, the golf ball casts a shadow on the wooden surface that changes with its position, while the rhinoceros scene shows reflections on the flooded street evolving as the animal moves. These effects are synthesized in the output rather than explicitly encoded in the color-coded voxel controls. Voxel appearance is also refreshable: visible history-frame observations update the cache when it is empty or the timestamp difference exceeds $\Delta_{\mathrm{mem}}$ (Sec.~3.4). This spatial--temporal strategy allows appearance to evolve while prioritizing long-term consistency.}

\clearpage
\subsection{\textcolor{black}{Memory Refresh Interval Ablation}}
\label{sec:refresh_interval}

\textcolor{black}{Memory refresh keeps appearance guidance responsive to environmental changes. Although the diffusion model synthesizes the final appearance rather than copying cached patches directly, outdated patches can still bias generation toward earlier lighting conditions. Refresh allows newly generated appearances to guide subsequent generation. As described in Sec.~\ref{sec:hybrid_memory}, an eligible update directly replaces the cached RGBA patch and its source timestamp when the cache is empty or the timestamp difference exceeds $\Delta_{\mathrm{mem}}$. We measure this interval in latent frames. Our default of 21 latent frames matches the prompt-switching segment length following LongLive~\citep{yang2025longlive}.}

\begin{figure}[!htbp]
\centering
\includegraphics[width=\linewidth]{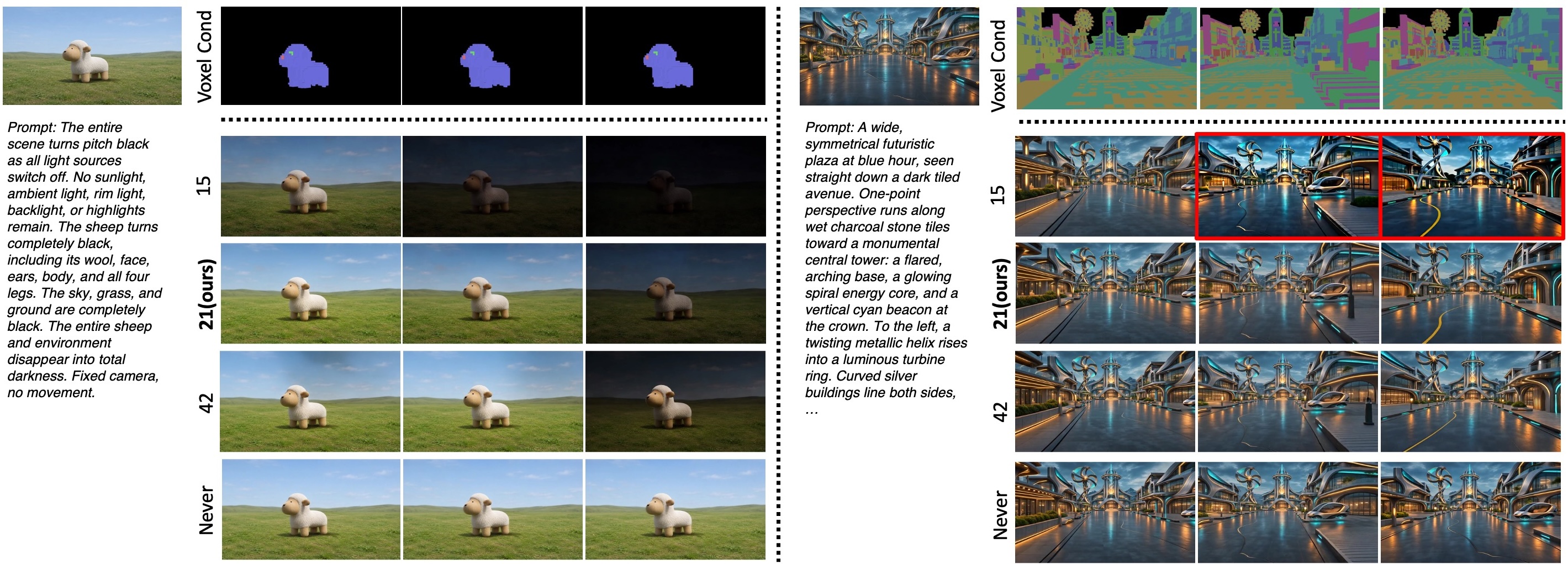}
\caption{\textcolor{black}{Qualitative ablation of the memory refresh interval, measured in latent frames. We compare 15, 21 (our default), 42, and no refresh (``Never''). Left: a fixed-camera scene is prompted to become dark; shorter intervals allow faster adaptation, whereas no refresh largely preserves the initial daytime appearance. Right: under camera motion, an interval of 15 produces more pronounced drift (red boxes), while longer intervals and no refresh better preserve appearance.}}
\label{fig:refresh_interval}
\end{figure}

\textcolor{black}{Figure~\ref{fig:refresh_interval} compares intervals of 15, 21, and 42 latent frames with a no-refresh setting. In the darkening scenario, 15 adapts fastest, and 21 also allows the scene and subject to darken. At 42, the background becomes darker but the sheep remains noticeably bright; without refresh, the scene largely retains its initial daytime appearance. In the camera-motion scenario, however, 15 produces more pronounced  appearance drift, while 21, 42, and no refresh are more stable. Frequent refresh can incorporate errors from generated observations into memory and propagate them through subsequent reuse. These qualitative results illustrate the trade-off between adaptation to appearance changes and long-term consistency, with 21 providing a reasonable balance in these examples.}

\end{document}